\pdfoutput=1
\documentclass[10pt,twocolumn,letterpaper]{article}
\ifdefined\pdfinclusioncopyfonts\pdfinclusioncopyfonts=1\fi

\usepackage[pagenumbers]{cvpr}

\definecolor{cvprblue}{rgb}{0.21,0.49,0.74}
\usepackage[pagebackref,breaklinks,colorlinks,allcolors=cvprblue]{hyperref}
\usepackage{booktabs,multirow,pifont,graphicx,amsmath,amssymb} 
\usepackage[table]{xcolor}
\usepackage{makecell}
\usepackage{array}
\newcommand{\cmark}{\ding{51}}
\newcommand{\xmark}{\ding{55}}

\definecolor{oursbg}{RGB}{226,242,236}
\usepackage{xcolor}

\usepackage{algorithm}
\usepackage{algpseudocode}
\usepackage{amsthm}

\def\confName{CVPR}
\def\confYear{2027}

\title{Harmony without Uniformity: \\Towards Weight-Free Multi-Reward Reinforcement Learning}

\author{
Xu Ma\textsuperscript{1,2}, Yitian Zhang\textsuperscript{2}, Xiaohang Zhan\textsuperscript{1}, Yilin Wang\textsuperscript{1}, Ding Liu\textsuperscript{1}, Yuqian Zhou\textsuperscript{1}, \\
Difan Liu\textsuperscript{1}, Yiqun Mei\textsuperscript{1}, Zihan Wang\textsuperscript{3}, Songtao Xu\textsuperscript{3}, Yun Fu\textsuperscript{2} \\
{ \textsuperscript{1}Adobe \quad \textsuperscript{2}Northeastern University \quad \textsuperscript{3}Abaka AI 
}
}

\makeatletter
\patchcmd{\@maketitle}{\vskip .375in}{\vskip .1in}{}{\PackageWarning{arxiv}{title spacing patch (top) failed}}
\patchcmd{\@maketitle}{\vspace*{12pt}}{\vspace*{6pt}}{}{\PackageWarning{arxiv}{title spacing patch (after authors) failed}}
\patchcmd{\@maketitle}{{\vspace*{24pt}}}{{\vspace*{12pt}}}{}{\PackageWarning{arxiv}{title spacing patch (title-authors) failed}}
\makeatother

\begin{document}
\maketitle
\begin{abstract}

\textbf{\textit{Rewards can harmonize without uniformity.}}

Multi-reward Reinforcement Learning (RL) has become an essential post-training stage for frontier models. A common assumption behind current methods is that rewards can be exchanged through weights, converting a multi-reward learning problem into a single-reward one by a weighted summation of (normalized) rewards. While simple, we challenge such an assumption behind.
First, rewards resist uniformity, as their entanglement complicates optimal weighting. Second, harmony is not a trade, demanding simultaneous improvement across all rewards. Third, uniformity breaks harmony, as it allows easily optimized rewards to dominate. 
In this work, we propose a weight-free multi-reward RL method, Harmony. Rather than combining rewards into scalar, Harmony judges each sample by the region of reward space it dominates, and trains the policy to enlarge this dominance volume. The rewards are never made uniform, yet they move in harmony. Requiring no weights, Harmony is bounded by the weakest reward, dynamically emphasizing the rewards on which each sample ranks lowest among its peers in each iteration. Furthermore, we empower Harmony with a Lagrangian constraint without hand-set weights to meet real-world scenarios that have detailed reward requirements, such as OCR in image generation.
Experiments across various text-to-image tasks and RL algorithms demonstrate that Harmony outperforms strong baselines and can steer a reward toward a specified target when required. Experiments on language models further show its generalization ability. Code is available at \href{https://github.com/ma-xu/Harmony}{https://github.com/ma-xu/Harmony}.

\end{abstract}
\vspace{-3mm}

\begin{table}[t]
\centering
\renewcommand{\arraystretch}{1.3}
\resizebox{0.93\linewidth}{!}{%
\begin{tabular}{@{}llc@{\hspace{3pt}}c@{\hspace{3pt}}c@{}}
\multirow{2}{*}{\textbf{Method}} & \multirow{2}{*}{\textbf{Aggregate Eq.}} & \textbf{Unit-} & \textbf{Weak}   & \textbf{Adv.} \\
                                 &                                         & \textbf{free}  & \textbf{aware} & \textbf{Sym} \\
\Xhline{3\arrayrulewidth}
Weighted sum~\cite{liu2026flow}  & $\sum_k w_k\, r_{ik}$                                      & \xmark & \xmark & \xmark \\
GDPO~\cite{liu2026gdpo}          & $\sum_k r_{ik}/\sigma^g_k$                                 & \xmark & \xmark & \xmark \\
CorrGRPO~\cite{hu2026corrgrpo}      & $\sum_k r_{ik}\big/\sqrt{\textstyle\sum_{k,l}\rho^g_{kl}}$ & \xmark & \xmark & \xmark \\
Pareto~\cite{lee2024parrot,lee2026flow}        & $\mathbf{1}\big[x_i\in\mathcal{P}_g\big]$                  & \cmark & \xmark & \xmark \\
\Xhline{3\arrayrulewidth}
\rowcolor{oursbg}
\textbf{Harmony \textit{{\scriptsize (ours)}}} & $\mathcal{N}_g\big(\textstyle\prod_k u_{ik}\big)$             & \cmark & \cmark & \cmark \\
\end{tabular}
}
\vspace{-2mm}
\caption{\textbf{How multiple rewards are aggregated.}
Each method merges the $K$ rewards $r_{ik}$ of image $x_i$ into one score within its group $g$.
$w_k$: weight; $\sigma^g_k$, $\rho^g$: in-group std and correlation; $\mathcal{P}_g$: in-group Pareto front;
$u_{ik}$: in-group percentile; $\mathcal{N}_g$: in-group rank to normal score.
For independent rewards, $\prod_k u_{ik}$ is the chance that $x_i$ beats a random group image on every reward.
\emph{Unit-free}: unchanged under any increasing transform of a reward.
\emph{Weak-aware}: a reward ranks low counts more.
\emph{Adv.\ Sym}: the $m$-th best and $m$-th worst get advantages of equal size and opposite sign.}
\label{tab:teaser_methods}
\vspace{-4mm}
\end{table}

\section{Introduction}
\label{sec:intro}
Nowadays, a single model is expected to meet different criteria at once, which requires it to learn from multiple rewards simultaneously.
As a result, multi-reward reinforcement learning (RL) has been a standard step in post-training stage.
In language models (LLMs), it enhances coding and tool calling abilities by rewarding correctness, format, and response length cooperatively~\cite{guo2025deepseek, yu2026dapo, liu2026gdpo, hu2026corrgrpo}.
In visual generation, it considers text-image alignment, visual quality, and human preference jointly~\cite{lee2024parrot,xue2025dancegrpo,liu2026flow,zheng2026diffusionnft,xu2026qwen}.
Regardless of the research directions and fields, a common practice is to aggregate (normalized) rewards by weighted summation, converting the multi-reward optimization problem into a single-reward learning solution.
While simple and effective, \textbf{a hidden assumption behind is: \textit{rewards are uniform and interchangeable, the weights indicate the rate at which they are exchanged.} }

\begin{figure}[!t]
    \centering
    \includegraphics[width=1\linewidth]{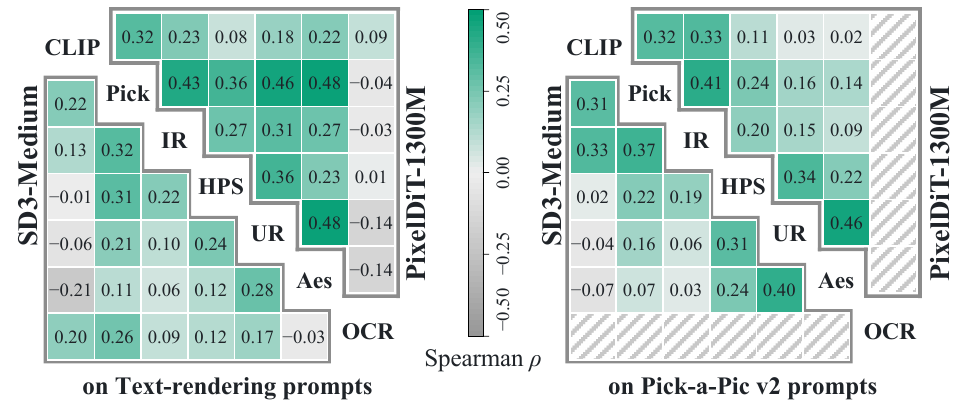}
    \vspace{-8mm}
    \caption{\textbf{Heterogeneous reward correlations.} Global Spearman $\rho$ over 4,000 prompts × 8 samples for different prompt sets and models, among CLIPScore (CLIP), PickScore (Pick), ImageReward (IR), HPSv3 (HPS), UnifiedReward (UR), Aesthetic Score 2.5 (Aes), and OCR. \textit{Correlations vary widely across reward pairs.}
}
    \label{fig:rewards_cooreclations}
    \vspace{-4mm}
\end{figure}

However, \textbf{\textit{rewards resist uniformity.}}
Every set of weights fixes an implicit exchange rate by quantifying how much gain in one reward makes up for a loss in another.
But are rewards truly interchangeable?
First, some rewards measure unrelated aspects, such as answer correctness and response length in LLMs, or OCR accuracy and aesthetics in image generation. A weighted sum of such rewards results in a meaningless reward scalar.
Second, rewards are with different magnitudes, and simple normalization cannot fully align them (see Sec.~\ref{sec:method:harmony}).
Besides, some rewards are closely entangled (see Fig.~\ref{fig:rewards_cooreclations}), making it  even harder to explore a reasonable weight scheme.
Together, weighted summation imposes a uniformity that rewards do not have.

We highlight that the imposed uniformity is not without consequences. 
\textbf{\textit{Harmony is not a trade}}. 
Weighted summation allows reward gains interchangeable, such that highly imbalanced rewards can yield the same aggregate score as balanced ones. In Tab.~\ref{tab:main}, for instance, CorrGRPO w/ norm.\ reaches the highest OCR score with DiffusionNFT ($0.942$) but trails GDPO in PickScore ($22.64$ vs.\ $23.75$) and ImageReward ($1.19$ vs.\ $1.37$). In practice, multi-reward learning should aim to improve all rewards in harmony, rather than trading one for another.
\textbf{\textit{Worse still, uniformity breaks harmony}}. 
By adding heterogeneous rewards in their raw units, weighted summation tends to favor rewards that are easier to improve or hack, while others may stagnate. As shown in Fig.~\ref{fig:analysis}a, under the weighted sum and CorrGRPO w/ norm., the weakest training reward stalls at $0.72$ and $0.67$ of the best level, while Harmony lifts it to $0.93$ (Sec.~\ref{sec:exp:analysis}). The problem is not in the choice of weights, but in an exchange rate fixed by the raw units of the rewards.

To address these issues, we present Harmony, a weight-free multi-reward RL method that aims harmony across rewards without imposing uniformity. 
Instead of summing different rewards into scalar, we consider dominated hypervolume in reward space.
Specifically, Harmony first converts each reward into percentile rank, eliminating differences in magnitude while preserving the relative order within group for each reward. 
We then calculate the product of log-scaled ranks (implemented with $\mathrm{SumLog}$) as rewards aggregation, which indicates the log-volume of the dominated space.
Notice that this implementation is weak-aware. Any low rank reward would greatly reduce the dominated volume even other rewards are high. We further normalize the volumes by their within-group ranks, resulting bounded advantages with symmetric positive and negative signals. 
Harmony is implementation-friendly, requiring no reward weights or reference, as summarized in Tab.~\ref{tab:teaser_methods}, and is unit-free, weak-aware, and advantage-symmetric. 
For practical tasks with explicit requirements (\textit{e.g.}, text rendering in image generation), we further extend Harmony to Harmony-$\lambda$ with a Lagrangian formulation. Instead of setting reward weights manually, we set a target for particular reward and a dual variable $\lambda$ is updated automatically according to the constraint violation, which adjusts the constrained reward's contribution while keeping the advantage scale unchanged. 
In short, our Harmony targets to improve all rewards without weighting, while Harmony-$\lambda$ allows prioritize specific rewards through explicit targets.

We evaluate Harmony on image generation with DiffusionNFT~\cite{zheng2026diffusionnft} and Flow-GRPO-Fast~\cite{liu2026flow} RL methods, and Safe RLHF~\cite{dai2024safe} on LLMs.
Without any manual-setting weights, Harmony ranks best in all four image settings on the averaged last five evaluations against weighted sum~\cite{liu2026flow}, GDPO~\cite{liu2026gdpo}, CorrGRPO~\cite{hu2026corrgrpo}, and Pareto~\cite{lee2024parrot,lee2026flow}.
Harmony-$\lambda$ further raises text accuracy at minimal to smaller cost to the other rewards than tuning weights does.
On Safe RLHF~\cite{dai2024safe} for LLMs, Harmony gives the most helpful model, and Harmony-$\lambda$ is more helpful with target objective.
Our contributions can be summarized as:
\begin{itemize}
\item We explicitly point out that weighted summation implies an ``exchange rate" between different rewards, making lagging rewards become stagnant.
\item We propose Harmony, a weight-free multi-reward RL method enjoys unit-free, weak-aware, and symmetric, with no hyper-parameters in its advantage rule. We further extend Harmony to Harmony-$\lambda$, introducing a requirement as a target via Lagrange constraint.
\item We validate the strong performance, the rationality, and the universality of Harmony via extensive experiments.
\end{itemize}

\section{Related Work}

\paragraph{Reinforcement Learning for Generative Model.} Reinforcement learning (RL) has been an essential stage for post-training generative models~\cite{guo2025deepseek,yang2025qwen3,team2026kimi,bai2025qwen3,xu2026qwen}. In large language models (LLMs), methods such as PPO~\cite{schulman2017proximal}, GRPO~\cite{guo2025deepseek}, and their variants optimize model behaviors through reward-driven policy updates, improving capabilities in reasoning, coding, and instruction following. In visual generation, DDPO~\cite{black2024training} and DPOK~\cite{fan2023dpok} introduced RL-based fine-tuning for diffusion models, while recent approaches, including Flow-GRPO~\cite{liu2026flow}, DanceGRPO~\cite{xue2025dancegrpo}, MixGRPO~\cite{li2026mixgrpo}, DiffusionNFT~\cite{zheng2026diffusionnft}, and Pref-GRPO~\cite{wang2025pref}, have explored different optimization strategies for diffusion and flow-based models. While these methods primarily investigate how policies are updated, our work focuses on how multiple rewards are converted into training advantages. Harmony is orthogonal to the underlying RL algorithm and is evaluated with both DiffusionNFT and Flow-GRPO-Fast, with additional experiments on LLMs.

\paragraph{Multi-Reward Reinforcement Learning. }
A common practice for multi-reward RL is to aggregate (normalized) rewards through weighted summation~\cite{guo2025deepseek}. Methods such as GDPO~\cite{liu2026gdpo}, MO-GRPO~\cite{ichihara2026mo}, CorrGRPO~\cite{hu2026corrgrpo}, and Multi-GRPO~\cite{lyu2025multi} investigate different strategies to combine multiple rewards, many of which retain additive aggregation and thus allow compensation across rewards. 
In addition, RDPO~\cite{bai2026multi} leverages percentile-based transformations to aggregate rewards additively.
Others adapt the weights during training~\cite{lu2025learning,yuan2026uncovering,zheng2026make} or balance per-reward gradients~\cite{zhao2026marble}, whereas Harmony sets no weights.
Some methods also study multi-reward RL within Pareto-framework, including Parrot~\cite{lee2024parrot}, Flow-Multi~\cite{lee2026flow}, and more~\cite{fan2026poca,li2026towards,ba2026pareto}.  
HVO~\cite{song2026balancing} and HaM~\cite{mukherjee2024multi} maximize  the raw rewards hypervolume against reference. LSC~\cite{wang2024transforming} sums the log-probabilities of beating a reference response. Nash bargaining~\cite{zhong2024provable} multiplies utilities above disagreement point.
Some methods~\cite{wierstra2014natural,salimans2017evolution} also explore reward ranks like us. 
Instead, Harmony multiplies in-group percentiles, the chance of beating a random group member on each reward, so it needs no reference and is invariant to monotonic reward transformations.
Motivated by practices and inspired by constrained optimization methods like Safe RLHF~\cite{dai2024safe}, PID Lagrangian~\cite{stooke2020responsive}, Constrained GRPO~\cite{girgis2026constrained}, and Constrained Diffusion~\cite{khalafi2024constrained}, we further extend our method with explicit reward targets using Lagrangian constraints.

\section{Method: Harmony}

\begin{figure}[!t]
    \centering
    \includegraphics[width=1\linewidth]{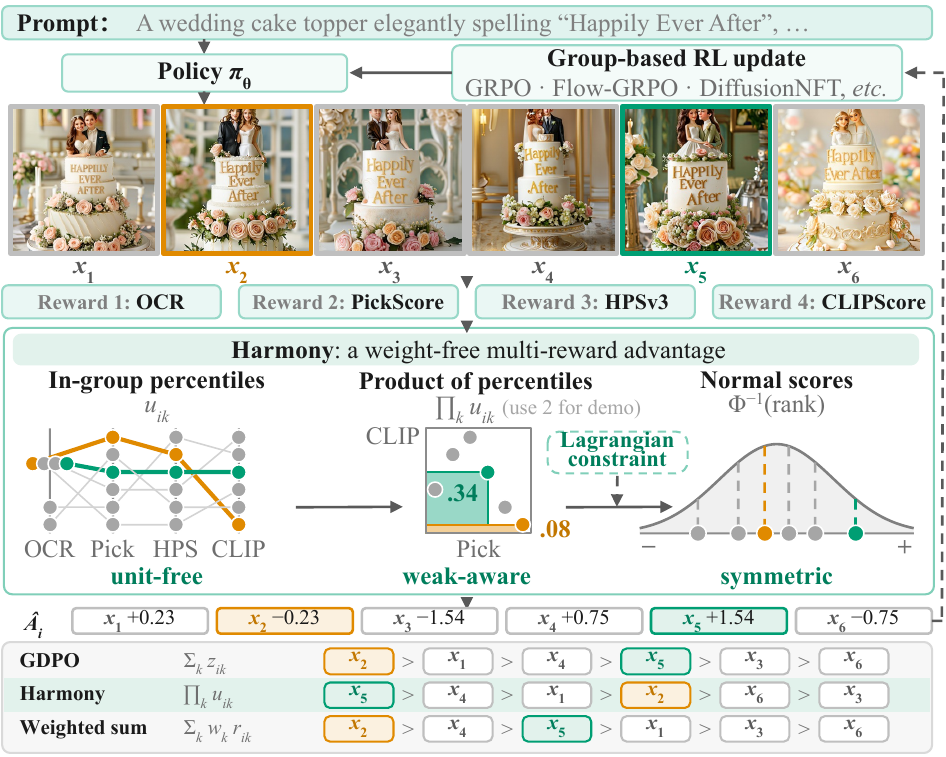}
    \vspace{-5mm}
    \caption{\textbf{Overview of Harmony.}
    $K$ rewards score a group of $G$ samples (six real rollouts shown) in their own units.
    Harmony ranks each reward within the group, multiplies the percentiles into a dominated volume (two of the $K$ axes shown), and maps its rank to normal scores, which any group-based RL algorithm uses as advantages $\hat{A}_i$.
    An optional Lagrangian constraint raises the exponent of a reward with a target.}
    \label{fig:method}
    \vspace{-3mm}
\end{figure}

\subsection{Preliminaries}
\label{sec:method:prelim}

\paragraph{Group-based RL.}
For a prompt $c$, group-based RL rolls out a group $g$ of $G$ samples $\{x_i\}_{i=1}^{G}$ from the policy $\pi_{\theta_{\mathrm{old}}}$ and assigns each sample a scalar advantage $A_i$.
In the case of a single reward $r$, GRPO~\cite{guo2025deepseek} sets $A_i=(r_i-\mu^g(r))/\sigma(r)$, where $\mu^g$ is the in-group mean and $\sigma$ is optional in-group or batch-wise std~\cite{shao2024deepseekmath,liu2026flow,liu2025understanding}. A clipped surrogate objective then reinforces samples with $A_i>0$ and suppresses those with $A_i<0$, and negative-aware fine-tuning~\cite{chen2026nft,zheng2026diffusionnft} uses $A_i$ to split positive from negative signals.
In both cases, the rewards reach the policy only through $A_i$, so how $A_i$ is computed is the key to multi-reward learning.

\paragraph{Multi-reward advantages.}
With $K$ rewards, sample $x_i$ receives $K$ scores $\left[r_{i1},\dots,r_{iK}\right]$.
GRPO-family methods first merge them into one score $R_i$, and then normalize it into the advantage:
\vspace{-3mm}
{\small
\begin{equation}
A_i=\frac{\tilde R_i}{\sigma^{\mathcal{B}}(\tilde R)},\qquad \tilde R_i=R_i-\mu^g(R),
\label{eq:adv}
\vspace{-3mm}
\end{equation}
}
where $\mu^g(R)$ is the mean of $R$ over the group of $x_i$, and $\sigma^{\mathcal{B}}(\tilde R)$ is the std of the centered scores over the batch $\mathcal{B}$ (all samples of one iteration). All our implementations use this batch std by default considering the performance and robustness~\cite{liu2025understanding,liu2026flow}.
Methods thus differ only in how they aggregate the rewards into $R_i$ (Tab.~\ref{tab:teaser_methods}).
The weighted sum, GDPO~\cite{liu2026gdpo}, and CorrGRPO~\cite{hu2026corrgrpo} are linear in the raw scores, $R_i=\sum_k c^g_k r_{ik}$, where $c^g_k$ is $w_k$ for the weighted sum, $1/\sigma^g_k$ for GDPO with $\sigma^g_k=\sigma^g(r_k)$ the in-group std of reward $k$, and $1/\sqrt{\sum_{k,l}\rho^g_{kl}}$ for CorrGRPO, shared by all rewards, with $\rho^g$ the in-group correlation matrix.
Besides, Pareto~\cite{lee2024parrot,lee2026flow} sets $R_i=\mathbf{1}[x_i\in\mathcal{P}_g]$, where $\mathcal{P}_g$ is the Pareto front.
Hence, a linear rule implies a fixed exchange rate that a reward $l$ is worth $c^g_l/c^g_k$ units of reward $k$.

\subsection{Harmony}
\label{sec:method:harmony}

The implicit exchange rate has two limitations: it is tied to the raw reward scale and fails to aware particular weak reward. Additionally,  Eq.~\eqref{eq:adv} further forces the merge rule itself to govern how each sample is adjusted for the distribution shape. Harmony mitigates these three issues in three corresponding steps (Fig.~\ref{fig:method}). As shown in Tab.~\ref{tab:teaser_methods}, each step is carefully designed to meet one specific requirement.

\vspace{2mm}
\noindent\textbf{In-group percentiles: unit-free.}
We emphasize that rewards differ in magnitude and their relative order is more reliable than the raw reward scores.
Hence, \textit{we require unit-free: the advantages remain same when rewards are transformed by a strictly increasing function.}
To achieve this, we replace each score with its in-group percentile,
\vspace{-3mm}
\begin{equation}
u_{ik}=\frac{1}{G}\sum_{j\in g}\Big(\mathbf{1}[r_{jk}<r_{ik}]+\tfrac{1}{2}\,\mathbf{1}[r_{jk}=r_{ik}]\Big).
\label{eq:percentile}
\vspace{-3mm}
\end{equation}
Like the normalization in GRPO, the in-group comparison removes prompt difficulty without external references.
No linear rule is unit-free.
The weighted sum and CorrGRPO depend on the raw scale of each reward, and GDPO rescales each reward by its in-group std but keeps the shape of its distribution.
A skewed reward, such as text rendering where most images succeed, thus still gives its rare failures far larger normalized values than a bell-shaped reward does, so scale normalization cannot balance the rewards.
While Pareto indicator is unit-free, it reduces each sample to a binary label, discarding the order within each side of the front.

\begin{algorithm}[t]
{\small
\caption{Harmony advantage for one iteration.}
\label{alg:harmony}
\begin{algorithmic}[1]
\Require scores $r_{ik}$ of all samples in the batch $\mathcal{B}$ on $K$ rewards
\For{each group $g$ and each reward $k$}
  \State $u_{ik}\gets$ in-group percentile of $r_{ik}$, $i\in g$ \Comment{Eq.~\eqref{eq:percentile}}
\EndFor
\For{each group $g$}
  \State $S_i\gets\sum_k\log u_{ik}$ for $i\in g$ \Comment{Eq.~\eqref{eq:product}}
  \State $R_i\gets\Phi^{-1}\big((m_i-\tfrac12)/G\big)$ for $i\in g$ \Comment{Eq.~\eqref{eq:normal}}
\EndFor
\State $A_i\gets\big(R_i-\mu^g(R)\big)/\sigma^{\mathcal{B}}(\tilde R)$ for $i\in\mathcal{B}$ \Comment{Eq.~\eqref{eq:adv}}
\State \Return $\{A_i\}_{i\in\mathcal{B}}$
\end{algorithmic}
}
\end{algorithm}

\vspace{2mm}
\noindent\textbf{Product of percentiles: weak-aware.}
Percentiles remove the differences in scale, but a summation of percentiles would re-introduce the exchange rate again. In addition, a sum lets a gain on one reward pay for a loss on another at the same rate for every sample, so the policy would improve the easiest reward first while the others stall (Sec.~\ref{sec:intro}).
Instead, we want the advantage of a sample also depends on its weakness, and therefore require \textit{weak-aware: a gain on a weaker reward is worth more than the same gain on a stronger one.}
Instead of directly summing up, Harmony considers percentiles product in log form:
\vspace{-1mm}
\begin{equation}
S_i=\sum_{k=1}^{K}\log u_{ik}=\log\prod_{k=1}^{K}u_{ik}.
\label{eq:product}
\vspace{-1mm}
\end{equation}
This equation shows a natural geometric interpretation.
In the rank space $[0,1]^K$, $\prod_k u_{ik}$ is the volume  that $x_i$ dominates.  It is also the probability that $x_i$ beats a random group member on every reward.
Hence, Harmony evaluates each sample based on dominated reward space, drawing a connection to the Nash bargaining product~\cite{nash1950bargaining}.
While product may still compensate rewards, the rate is set by ranks dynamically and the  improvement of weakest reward counts most (Supp.~\ref{sec:supp:proofs}). Linear rules use  same rate for every sample, and the Pareto treats all samples on the front equally, even those most rewards are poor. Neither is weak-aware.

\vspace{2mm}
\noindent\textbf{Normal scores: symmetric advantages.}
While the logarithm product makes $S_i$ weak-aware, it also introduces skewness.
Logarithm is asymmetrical function, making the output steep near $0$ and flat near $1$. When directly apply $S_i$ as $R_i$, we notice $4.3\%$ text-rendering samples receive advantages below $-2$, but none receive advantages above $+2$.
As a result, the policy drifts away from its own samples distribution (Sec.~\ref{sec:exp:ablation}) when we push the dominance.
We therefore require \textit{symmetric advantages: the $m$-th best and $m$-th worst samples in each group receive advantages of equal magnitude and opposite signs, regardless of the reward distribution.}
Harmony keeps the order of $S_i$ and replaces its values with normal scores,
\vspace{-2mm}
\begin{equation}
R_i=\mathcal{N}_g(S_i)=\Phi^{-1}\big((m_i-\tfrac12)/G\big),
\label{eq:normal}
\vspace{-1mm}
\end{equation}
where $\Phi$ is the standard normal CDF and $m_i$ is the rank of $S_i$ within its group, starting from the lowest. Tied samples receive their average rank.
Without ties, every group has  same $G$ normal scores (\textit{e.g.,} bounded by $\pm 2.04$ for $G=24$). 
The product determines the ranking of samples, while the normal scores determine advantages magnitude.

\vspace{2mm}
\noindent\textbf{Harmony advantage.}
The normal scores enter Eq.~\eqref{eq:adv} like any other $R_i$.
Without ties, Eq.~\eqref{eq:adv} only rescales them, and with ties, as for a discrete reward such as OCR, it restores zero mean and unit scale.
Harmony takes $K+1$ sorts of $G$ numbers per group (Alg.~\ref{alg:harmony}), requires no weights, hyper-parameters, or reference samples, and replaces only the advantage step of an RL algorithm.

\subsection{Harmony-$\lambda$: Lagrangian Targets}
\label{sec:method:lambda}

Harmony treats all rewards equally, but the final values still depend on the underlying RL algorithm. 
However, some applications have specific requirements, \eg, rendered text must be legible.
Such requirements are difficult to be included through reward weights, since the weight needed to reach a given OCR score depends on the RL algorithm and the other rewards (Sec.~\ref{sec:exp:tuned}).
In contrast, a reward target specifies the desired OCR score directly.
With $J(\theta)$ the multi-reward objective and $\mathcal{C}$ the set of rewards that carry a target $b_k$, we consider
\vspace{-2mm}
\begin{equation}
\max_{\theta}\ J(\theta)\quad\text{s.t.}\quad \mathbb{E}_{\pi_\theta}[r_k]\ge b_k,\ \ k\in\mathcal{C},
\label{eq:constrained}
\vspace{-1mm}
\end{equation}
and its Lagrangian relaxation $\min_{\lambda\ge0}\max_{\theta}\mathcal{L}(\theta,\lambda)$, with one multiplier $\lambda_k\ge0$ per target,
\vspace{-2mm}
\begin{equation}
\mathcal{L}(\theta,\lambda)=J(\theta)+\sum_{k\in\mathcal{C}}\lambda_k\big(\mathbb{E}_{\pi_\theta}[r_k]-b_k\big).
\label{eq:lagrangian}
\vspace{-1mm}
\end{equation}

\paragraph{Weighted product.}
For a fixed $\lambda$, the exact inner maximization would add $\lambda_k r_{ik}$ to the score, which reintroduces the exchange rate that we avoid.
Instead, we keep the ordinal form of Harmony and measure reward $k$ by $\log u_{ik}$:
\vspace{-2mm}
\begin{equation}
R_i=\mathcal{N}_g\Big(\sum_{k=1}^{K}(1+\lambda_k)\log u_{ik}\Big).
\label{eq:weighted}
\end{equation}
Eq.~\eqref{eq:weighted} is thus a rank-based surrogate of the inner step rather than its exact solution. Like $\lambda_k r_{ik}$, a larger $\lambda_k$ moves samples that rank higher up the order. $\lambda_k=0$ recovers Harmony, and $1+\lambda_k$ sets the bargaining power of reward $k$.

\begin{table*}[!t]
\centering
\resizebox{0.99\linewidth}{!}{%
\begin{tabular}{@{}l*{13}{c}@{}}
\toprule
\multirow{3}{*}[-1ex]{\textbf{Method}} & \multicolumn{4}{c}{\textbf{Training rewards} $\uparrow$} & \multicolumn{5}{c}{\textbf{Held-out rewards} $\uparrow$} & \multicolumn{4}{c}{\textbf{Rank} $\downarrow$} \\
\cmidrule(lr){2-5} \cmidrule(lr){6-10} \cmidrule(lr){11-14}
 & \multirow{2}{*}[-0.5ex]{\textbf{OCR}} & \multirow{2}{*}[-0.5ex]{\textbf{PickScore}} & \multirow{2}{*}[-0.5ex]{\textbf{HPSv3}} & \multirow{2}{*}[-0.5ex]{\textbf{CLIPScore}} & \multirow{2}{*}[-0.5ex]{\textbf{OCR-VL}} & \multirow{2}{*}[-0.5ex]{\textbf{ImgRwd}} & \multirow{2}{*}[-0.5ex]{\textbf{Aesthetic}} & \multirow{2}{*}[-0.5ex]{\textbf{UniRwd}} & \multirow{2}{*}[-0.5ex]{\textbf{UniRwd-A}} & \multicolumn{2}{c}{\textbf{Last}} & \multicolumn{2}{c}{\textbf{Last 5}} \\
\cmidrule(lr){11-12} \cmidrule(lr){13-14}
 & & & & & & & & & & \textbf{Mean} & \textbf{Rank} & \textbf{Mean} & \textbf{Rank} \\
\midrule
\multicolumn{14}{c}{\textbf{\textit{Text rendering,   \quad DiffusionNFT}}~\cite{zheng2026diffusionnft}} \\
\textbf{Base} & 0.117 & 20.20 & 1.14 & 26.93 & 0.101 & $-$0.303 & 5.20 & 2.868 & 2.653 & -- & -- & -- & -- \\
\hspace{0.5em}$\scriptstyle+$ Weighted Sum~\cite{liu2026flow} & 0.903 & 22.81 & 15.07 & 32.19 & 0.912 & 1.204 & 5.28 & 3.258 & 3.135 & 4.78 & 6 & 4.56 & 5 \\
\hspace{0.5em}$\scriptstyle+$ Weighted Sum (tuned $w$) & \underline{0.937} & 22.52 & 13.83 & 31.64 & \underline{0.939} & 1.080 & 5.18 & 3.207 & 3.103 & 6.00 & 7 & 6.00 & 7 \\
\hspace{0.5em}$\scriptstyle+$ GDPO~\cite{liu2026gdpo} & 0.887 & \underline{23.75} & 14.97 & 32.57 & 0.912 & \underline{1.366} & \textbf{5.56} & \underline{3.309} & \underline{3.188} & \underline{2.78} & \underline{2} & \underline{2.89} & \underline{2} \\
\hspace{0.5em}$\scriptstyle+$ CorrGRPO~\cite{hu2026corrgrpo} & 0.674 & 22.22 & 12.43 & 31.84 & 0.729 & 0.973 & 5.25 & 3.180 & 3.052 & 7.67 & 8 & 7.67 & 8 \\
\hspace{0.5em}$\scriptstyle+$ CorrGRPO w/ norm. & \textbf{0.942} & 22.64 & \underline{15.19} & 32.02 & \textbf{0.944} & 1.190 & 5.16 & 3.253 & 3.131 & 4.56 & 5 & 4.67 & 6 \\
\hspace{0.5em}$\scriptstyle+$ Pareto~\cite{lee2024parrot,lee2026flow} & 0.773 & 23.52 & 14.89 & \underline{32.79} & 0.838 & 1.351 & 5.44 & 3.283 & 3.162 & 4.44 & 4 & 4.44 & 4 \\
\rowcolor{oursbg} \hspace{0.5em}$\scriptstyle+$ \textbf{Harmony \textit{\scriptsize (ours)}} & 0.879 & \textbf{23.83} & \textbf{15.48} & \textbf{32.83} & 0.907 & \textbf{1.410} & 5.46 & \textbf{3.338} & \textbf{3.209} & \textbf{2.33} & \textbf{1} & \textbf{2.33} & \textbf{1} \\
\rowcolor{oursbg} \hspace{0.5em}$\scriptstyle+$ \textbf{Harmony-$\lambda$ \textit{\scriptsize (ours)}} & 0.916 & 23.50 & 14.95 & 32.24 & 0.929 & 1.306 & \underline{5.49} & 3.295 & 3.182 & 3.44 & 3 & 3.44 & 3 \\
\midrule
\multicolumn{14}{c}{\textbf{\textit{Text rendering,  \quad Flow-GRPO-Fast}}~\cite{liu2026flow}} \\
\textbf{Base} & 0.116 & 20.20 & 1.15 & 26.92 & 0.101 & $-$0.303 & 5.20 & 2.871 & 2.653 & -- & -- & -- & -- \\
\hspace{0.5em}$\scriptstyle+$ Weighted Sum~\cite{liu2026flow} & 0.912 & 23.01 & 15.32 & 32.66 & 0.917 & 1.244 & 5.35 & 3.270 & 3.147 & 5.56 & 7 & 5.78 & 8 \\
\hspace{0.5em}$\scriptstyle+$ Weighted Sum (tuned $w$) & \textbf{0.942} & 22.81 & 15.27 & 32.60 & \textbf{0.943} & 1.253 & 5.19 & 3.256 & 3.166 & 5.56 & 7 & 5.50 & 7 \\
\hspace{0.5em}$\scriptstyle+$ GDPO~\cite{liu2026gdpo} & 0.816 & \textbf{24.09} & 15.27 & \underline{33.26} & 0.867 & \textbf{1.464} & \textbf{5.58} & 3.312 & \underline{3.205} & 3.22 & 3 & \underline{3.17} & \underline{2} \\
\hspace{0.5em}$\scriptstyle+$ CorrGRPO~\cite{hu2026corrgrpo} & \underline{0.924} & 23.11 & \textbf{15.47} & 32.14 & \underline{0.930} & 1.266 & 5.38 & 3.268 & 3.160 & 5.22 & 5 & 4.67 & 4 \\
\hspace{0.5em}$\scriptstyle+$ CorrGRPO w/ norm. & 0.923 & 22.92 & 15.41 & 32.70 & 0.925 & 1.310 & 5.06 & 3.254 & 3.165 & 5.11 & 4 & 5.44 & 6 \\
\hspace{0.5em}$\scriptstyle+$ Pareto~\cite{lee2024parrot,lee2026flow} & 0.699 & 23.57 & 15.23 & 32.95 & 0.803 & 1.377 & \underline{5.57} & 3.303 & 3.181 & 5.22 & 5 & 5.00 & 5 \\
\rowcolor{oursbg} \hspace{0.5em}$\scriptstyle+$ \textbf{Harmony \textit{\scriptsize (ours)}} & 0.814 & \underline{24.03} & \underline{15.45} & \textbf{33.63} & 0.866 & \underline{1.448} & 5.52 & \textbf{3.329} & \textbf{3.211} & \textbf{3.00} & \textbf{1} & \textbf{2.94} & \textbf{1} \\
\rowcolor{oursbg} \hspace{0.5em}$\scriptstyle+$ \textbf{Harmony-$\lambda$ \textit{\scriptsize (ours)}} & 0.899 & 23.94 & \underline{15.45} & 32.90 & 0.916 & 1.397 & 5.47 & \underline{3.316} & 3.192 & \underline{3.11} & \underline{2} & 3.50 & 3 \\
\midrule[\heavyrulewidth]
\addlinespace[0.5em]
\midrule[\heavyrulewidth]
\multicolumn{14}{c}{\textbf{\textit{General, \quad DiffusionNFT}}~\cite{zheng2026diffusionnft}} \\
\textbf{Base} & -- & 19.97 & 3.01 & 24.56 & -- & $-$0.427 & 5.33 & 2.860 & 2.715 & -- & -- & -- & -- \\
\hspace{0.5em}$\scriptstyle+$ Weighted Sum~\cite{liu2026flow} & -- & 21.89 & \textbf{13.97} & \underline{30.34} & -- & 1.496 & 5.01 & 3.312 & 3.122 & 3.43 & 3 & 3.43 & 3 \\
\hspace{0.5em}$\scriptstyle+$ Weighted Sum (tuned $w$) & -- & 22.04 & \underline{13.55} & \textbf{30.79} & -- & 1.474 & 5.16 & 3.286 & 3.103 & 3.57 & 4 & 3.57 & 4 \\
\hspace{0.5em}$\scriptstyle+$ GDPO~\cite{liu2026gdpo} & -- & \underline{23.29} & 13.51 & 29.91 & -- & \underline{1.562} & \underline{5.99} & 3.327 & \underline{3.153} & \textbf{2.14} & \textbf{1} & \underline{2.43} & \underline{2} \\
\hspace{0.5em}$\scriptstyle+$ CorrGRPO~\cite{hu2026corrgrpo} & -- & 22.23 & 13.48 & 27.58 & -- & 1.402 & 5.91 & \underline{3.328} & 3.093 & 3.86 & 5 & 3.86 & 5 \\
\hspace{0.5em}$\scriptstyle+$ CorrGRPO w/ norm. & -- & 21.14 & 11.41 & 26.74 & -- & 1.029 & 5.36 & 3.255 & 3.004 & 5.71 & 6 & 5.71 & 6 \\
\hspace{0.5em}$\scriptstyle+$ Pareto~\cite{lee2024parrot,lee2026flow} & -- & 16.46 & $-$8.54 & 12.65 & -- & $-$2.273 & 3.75 & 2.215 & 1.303 & 7.00 & 7 & 7.00 & 7 \\
\rowcolor{oursbg} \hspace{0.5em}$\scriptstyle+$ \textbf{Harmony \textit{\scriptsize (ours)}} & -- & \textbf{23.41} & 13.23 & 28.90 & -- & \textbf{1.567} & \textbf{6.19} & \textbf{3.358} & \textbf{3.156} & \underline{2.29} & \underline{2} & \textbf{2.00} & \textbf{1} \\
\midrule
\multicolumn{14}{c}{\textbf{\textit{General,  \quad Flow-GRPO-Fast}}~\cite{liu2026flow}} \\
\textbf{Base} & -- & 19.97 & 3.01 & 24.56 & -- & $-$0.426 & 5.33 & 2.860 & 2.717 & -- & -- & -- & -- \\
\hspace{0.5em}$\scriptstyle+$ Weighted Sum~\cite{liu2026flow} & -- & 22.32 & \textbf{13.26} & 28.53 & -- & \underline{1.460} & 5.70 & 3.289 & 3.107 & 3.14 & 3 & 3.29 & 3 \\
\hspace{0.5em}$\scriptstyle+$ Weighted Sum (tuned $w$) & -- & 22.23 & 12.83 & \textbf{29.09} & -- & 1.455 & 5.58 & 3.252 & 3.093 & 4.71 & 5 & 4.93 & 5 \\
\hspace{0.5em}$\scriptstyle+$ GDPO~\cite{liu2026gdpo} & -- & \textbf{23.13} & 12.97 & 28.88 & -- & 1.456 & \textbf{5.86} & 3.278 & \underline{3.123} & \underline{2.57} & \underline{2} & \underline{2.57} & \underline{2} \\
\hspace{0.5em}$\scriptstyle+$ CorrGRPO~\cite{hu2026corrgrpo} & -- & 22.30 & 12.83 & 27.78 & -- & 1.412 & 5.82 & \underline{3.292} & 3.099 & 4.14 & 4 & 4.64 & 4 \\
\hspace{0.5em}$\scriptstyle+$ CorrGRPO w/ norm. & -- & 21.99 & \underline{13.10} & 28.90 & -- & 1.434 & 5.47 & 3.259 & 3.089 & 5.43 & 6 & 5.14 & 6 \\
\hspace{0.5em}$\scriptstyle+$ Pareto~\cite{lee2024parrot,lee2026flow} & -- & 22.65 & 12.12 & 28.13 & -- & 1.353 & 5.75 & 3.256 & 3.091 & 5.57 & 7 & 5.57 & 7 \\
\rowcolor{oursbg} \hspace{0.5em}$\scriptstyle+$ \textbf{Harmony \textit{\scriptsize (ours)}} & -- & \underline{23.05} & 12.89 & \underline{28.97} & -- & \textbf{1.467} & \underline{5.83} & \textbf{3.295} & \textbf{3.137} & \textbf{2.43} & \textbf{1} & \textbf{1.86} & \textbf{1} \\
\bottomrule
\end{tabular}
}
\vspace{-3mm}
\caption{\textbf{Comparison with multi-reward RL baselines.} SD3.5-M post-trained with DiffusionNFT and Flow-GRPO-Fast on text rendering and general prompts.  We report mean last 5 evaluation scores for each reward to reduce evaluation noise. Best in \textbf{bold}, second \underline{underlined}.}
\label{tab:main}
\vspace{-3mm}
\end{table*}

\paragraph{Dual update.}
The outer minimization moves $\lambda_k$ against $\partial\mathcal{L}/\partial\lambda_k=\mathbb{E}_{\pi_\theta}[r_k]-b_k$, and we take one projected step before computing the advantages for each iteration~\cite{stooke2020responsive,dai2024safe}:
\begin{equation}
\lambda_k\leftarrow\operatorname{clip}\Big(\lambda_k+\eta\,\frac{b_k-\bar r_k}{\bar\sigma_k},\ 0,\ \lambda_{\max}\Big),
\label{eq:dual}
\end{equation}
where $\bar r_k$ is the running mean of $r_k$,  normalization by the in-group std $\bar\sigma_k$ allows a shared step size $\eta$ across rewards.
For text rendering we use $\eta=0.3$ and $\lambda_{\max}=2$.

\paragraph{Unchanged advantage scale.}
Since Eq.~\eqref{eq:weighted} still uses normal scores, the target changes the ranking of samples without changing the scale of their advantages.
Instead, directly adding $\lambda_k$ times the centered reward to the advantage would increase the update magnitude as $\lambda_k$ grows, potentially destabilizing training (Sec.~\ref{sec:exp:ablation} and ~\cite{girgis2026constrained}).

\section{Experiments}

\begin{figure*}[t]
    \centering
    \vspace{-2mm}
    \includegraphics[width=0.97\textwidth]{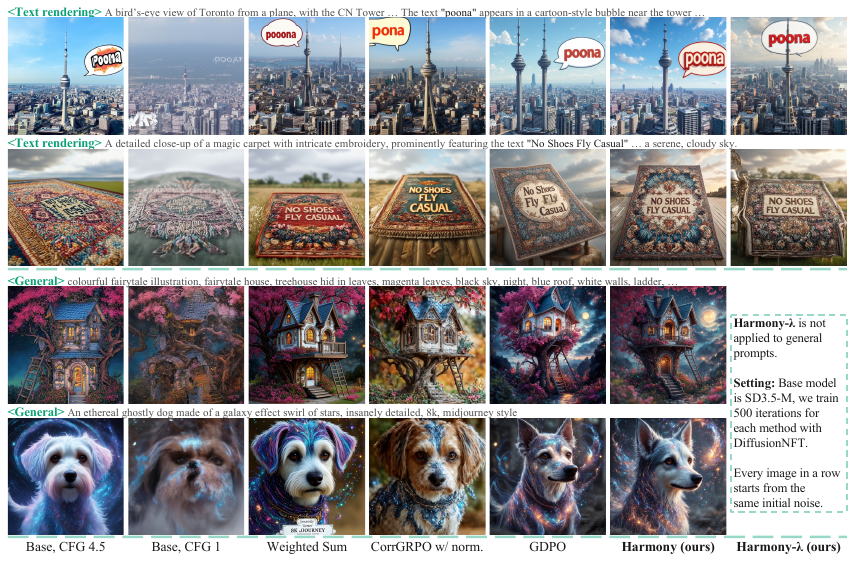}
    \vspace{-5mm}
    \caption{\textbf{Visual comparison.} The text-rendering rows show text that Harmony renders and the baselines misspell, and Supp.~\ref{sec:supp:img:samples} shows uniformly drawn prompts. Base is SD3.5-M before RL at its default guidance scale of $4.5$ and at scale $1$.}
    \label{fig:samples}
    \vspace{-3mm}
\end{figure*}

We evaluate Harmony on both text-to-image generation (Secs.~\ref{sec:exp:setup}--\ref{sec:exp:ablation}) and language models (Sec.~\ref{sec:exp:llm}).

\subsection{Text-to-Image Generation Setup}
\label{sec:exp:setup}

\begin{figure*}[t]
    \centering
    \includegraphics[width=\textwidth]{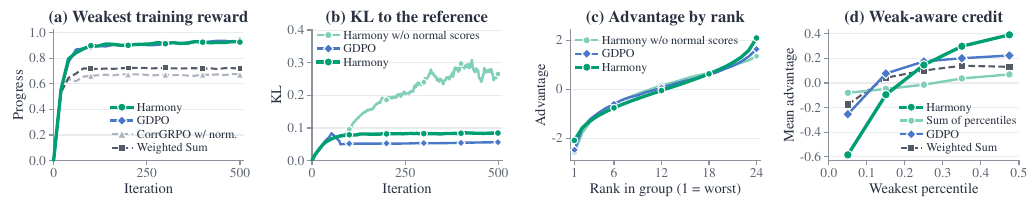}
    \vspace{-7mm}
    \caption{\textbf{Training dynamics and credit} on text rendering with DiffusionNFT.
    (a) Progress of each method's weakest training reward, $(v-v_{\text{base}})/(v_{\text{best}}-v_{\text{base}})$ with $v_{\text{best}}$ the best final level in Tab.~\ref{tab:main}.
    (b) KL to the reference model, 25-iteration moving average.
    (c) Mean advantage by in-group rank (48 groups of 24 images, iteration 100).
    (d) Mean advantage of training samples with mean in-group percentile in $[0.45,0.55]$, binned by their lowest percentile (2,071 samples).}
    \label{fig:analysis}
    \vspace{-4mm}
\end{figure*}

\paragraph{Models and tasks.}
We consider SD3.5-M~\cite{esser2024scaling} as our base model and  finetune it with LoRA~\cite{hu2021lora} using DiffusionNFT~\cite{zheng2026diffusionnft} and Flow-GRPO-Fast~\cite{liu2026flow}.
We sample 48 prompts and 24 images per prompt for each iteration, and train 500 iterations for every run.
\emph{Text rendering} uses the OCR prompts of Flow-GRPO and trains on OCR accuracy, PickScore~\cite{kirstain2023pick}, HPSv3~\cite{ma2025hpsv3}, and CLIPScore~\cite{hessel2021clipscore}.
\emph{General} uses SFW Pick-a-Pic prompts from Flow-GRPO and trains on PickScore, HPSv3, and CLIPScore, the multi-reward recipe of DiffusionNFT with HPSv3 replacing HPSv2.
Five held-out rewards are considered for evaluation, including a stricter text reader (OCR-VL), ImageReward~\cite{xu2023imagereward}, aesthetic predictor V2.5~\cite{schuhmann2022laion}, and UnifiedReward with its alignment score (UniRwd-A)~\cite{wang2025unified}.
Please see Supp.~\ref{sec:supp:img:impl} for details.

\noindent\textbf{Evaluation.}
We evaluate the Exponential Moving Average (EMA) model every 20 iterations and fix noise and seed for fair comparison.
We report reward scores averaged over the last five evaluations.
We also rank methods on each reward and report the mean rank at the final evaluation and averaged over the last five evaluations to reduce randomness.

\noindent\textbf{Baselines.}
We compare with weighted sum~\cite{liu2026flow}, GDPO~\cite{liu2026gdpo}, CorrGRPO~\cite{hu2026corrgrpo}, CorrGRPO with batch-std normalization (w/ norm.), and our implemented Pareto~\cite{lee2024parrot,lee2026flow}.
All methods differ only in how the rewards become advantages.
On general prompts with DiffusionNFT,  we scale Harmony's advantage by $0.35$ to match the original training recipe, please see Supp.~\ref{sec:supp:img:general} for detailed analysis.

\subsection{Main Results}
\label{sec:exp:main}

\begin{figure*}[t]
    \centering
    \vspace{-2mm}
    \includegraphics[width=0.98\textwidth]{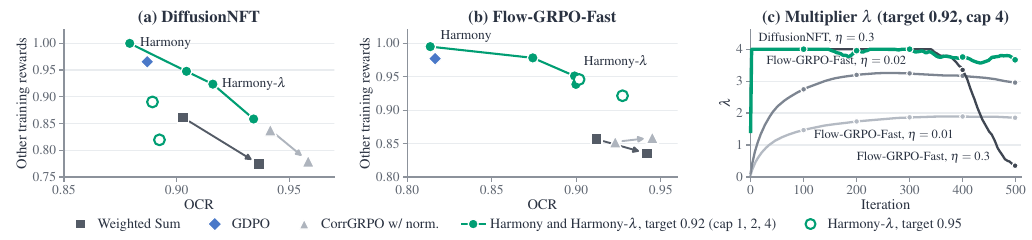}
    \vspace{-2mm}
    \caption{\textbf{Targets or weights.} (a, b) Text rendering, iterations 420--500: test OCR against the mean progress of the other three training rewards.
    Arrows go from equal to tuned weights.
    The green line joins Harmony and Harmony-$\lambda$ with target $0.92$ as the cap $\lambda_{\max}$ grows from $1$ to $4$, hollow circles mark the target $0.95$.
    (c) $\lambda$ during training (target $0.92$, cap $4$) with dual step $\eta$.}
    \label{fig:targets}
    \vspace{-3mm}
\end{figure*}

Without any weights, Harmony has the best mean rank over the last five evaluations for all settings in Tab.~\ref{tab:main}, and ranks first or second at the final evaluation.
On text rendering with DiffusionNFT, Harmony shows the highest PickScore, HPSv3, CLIPScore, ImageReward, and both UnifiedReward scores.
The weighted sum and CorrGRPO w/ norm.\ instead reach higher OCR but perform much worse in other rewards; when OCR itself is the priority, Harmony-$\lambda$ raises it at a smaller cost (Sec.~\ref{sec:exp:tuned}). For example, CorrGRPO w/ norm.\ only achieves $22.64$ in PickScore and $1.19$ in ImageReward, versus Harmony's $23.83$ and $1.41$.
On general prompts, Harmony also achieves the best ImageReward and both UnifiedReward scores with both RL methods.
Fig.~\ref{fig:samples} presents some examples for visualization.

\noindent\textbf{Is the gain real?}
Higher reward score does not always mean better generation~\cite{gao2023scaling}. Here, we evaluate beyond the rewards.
After resizing and JPEG compression, Harmony still outperforms strong baseline GDPO on HPSv3 in three of the four settings ($z=6$ to $13$ across prompts), suggesting that its gains are not due to HPSv3-specific artifacts.
In contrast, the weighted sum, CorrGRPO w/ norm., and Pareto perform much worse than GDPO. See Supp.~\ref{sec:supp:img:hack} for details.
Besides, using GPT-4.1~\cite{openai2025gpt41} as a judge, we see  Harmony performs better than GDPO on $58.6\%$ of prompts and wins weighted sum on $71.8\%$, with both image orders evaluated to avoid position bias.
Harmony also beats the weighted sum in all four settings ($61.8\%$--$75.3\%$) and is never worse than GDPO in overall preference (see Tab.~\ref{tab:supp:judge}).
With same prompts and initial noise, Harmony's images dominate the baselines' on more prompts than the reverse in all four settings (see Supp.~\ref{sec:supp:img:paired}).

\vspace{1mm}
\noindent\textbf{Lifting the weakest reward.}
\label{sec:exp:analysis}
We notice that all methods improve HPSv3 first and faster (see Supp. Fig.~\ref{fig:supp:dynamics}).
On text rendering with DiffusionNFT, they achieve $84$--$89\%$ of their final HPSv3 gains by only 20 iterations, but only $59$--$66\%$ for OCR.
The key difference is whether the weaker rewards can catch up (Fig.~\ref{fig:analysis}a).
Experimentally, weighted sum and CorrGRPO w/ norm. lift the weakest reward to $0.72$ and $0.67$ of the best level, while Harmony lifts to $0.93$ (GDPO also avoids this stall).
Similar phenomenon can also be observed with Flow-GRPO-Fast, where Harmony lifts the weakest reward to $0.87$ and $0.96$ of the best level across the two tasks, while the weighted sum and CorrGRPO w/ norm.\ leave PickScore at $0.74$ or below (Supp.~\ref{sec:supp:img:dynamics}).

\subsection{Targets or Weights}
\label{sec:exp:tuned}

Fig.~\ref{fig:targets} shows OCR score \textit{vs.} the normalized progress of the other three training rewards.
Clearly, adjusting weights only balances a baseline's trade-off.
With DiffusionNFT, tuning the weighted sum baseline raises OCR from $0.903$ to $0.937$ while the other rewards fall from $0.86$ to $0.77$ of the best progress, and the tuned version even performs worse (see Supp.~\ref{sec:supp:img:tuned}).
A reward target for Harmony instead presents a better curve.
With DiffusionNFT, Harmony-$\lambda$ reaches an OCR score of $0.916$, above the weighted sum's $0.903$, while keeping more of the other rewards ($0.92$ vs.\ $0.86$), and with Flow-GRPO-Fast a target of $0.95$ reaches $0.927$, above CorrGRPO w/ norm. ($0.923$), at a much smaller cost ($0.92$ vs.\ $0.85$).
In Harmony-$\lambda$, the multiplier follows the constraint violation instead of being set. With the same target and cap, it stays near the cap with DiffusionNFT, whose rollouts hover around the target ($3.67$ at the end), and falls to $0.35$ with Flow-GRPO-Fast once the target is met (see Fig.~\ref{fig:targets}c and Supp.~\ref{sec:supp:img:lambda}).
Across different targets and multiplier caps, Harmony-$\lambda$ consistently improves OCR over Harmony across all 12 tested configurations (see Tab.~\ref{tab:supp:lambda}), showing our design is effective and robust.

\subsection{Ablation Study}
\label{sec:exp:ablation}

\begin{table}[t]
\centering
\setlength{\tabcolsep}{2.5pt}
\resizebox{\linewidth}{!}{%
\begin{tabular}{@{}lllccccc@{}}
\toprule
\textbf{Variant} & \textbf{Order} $S_i$ & \textbf{Values} & \textbf{Rank}$\downarrow$ & \textbf{OCR} & \textbf{Pick} & \textbf{HPS} & \textbf{CLIP} \\
\midrule
\rowcolor{oursbg} \textbf{Harmony} & $\sum_k\log u_{ik}$ & normal & \textbf{2.44} & 0.879 & \underline{23.83} & \textbf{15.48} & \underline{32.83} \\
 & $\sum_k u_{ik}$ & normal & \underline{3.33} & 0.850 & \textbf{23.90} & \underline{15.27} & \textbf{32.94} \\
 & $\sum_k\log u_{ik}$ & raw & 4.11 & 0.875 & 23.67 & 15.12 & 32.72 \\
 & $\sum_k\log u_{ik}$ & batch normal & 6.22 & 0.858 & 23.51 & 14.86 & 32.72 \\
\midrule
Weighted Sum & $\sum_k w_k r_{ik}$ & raw & 6.44 & \underline{0.903} & 22.81 & 15.07 & 32.19 \\
GDPO & $\sum_k z_{ik}$ & raw & 4.33 & 0.887 & 23.75 & 14.97 & 32.57 \\
CorrGRPO & $\sum_k w_k r_{ik}$ & raw & 9.89 & 0.674 & 22.22 & 12.43 & 31.84 \\
CorrGRPO w/ norm. & $\sum_k w_k r_{ik}$ & raw & 6.67 & \textbf{0.942} & 22.64 & 15.19 & 32.02 \\
Pareto & Pareto & raw & 6.89 & 0.773 & 23.52 & 14.89 & 32.79 \\
\bottomrule
\end{tabular}
}
\vspace{-3mm}
\caption{\textbf{Ablation of Harmony's components,} text rendering with DiffusionNFT. Rank: mean rank over all nine rewards among all rows of this block in Tab.~\ref{tab:supp:ablation}, four of them shown and abbreviated as in Fig.~\ref{fig:rewards_cooreclations}. Test-set means over iterations 420--500.}
\label{tab:ablation}
\vspace{-3mm}
\end{table}

We ablate each step of Harmony with DiffusionNFT, and present the results in Tab.~\ref{tab:ablation}.
Harmony achieves the best rank across all nine rewards, ahead of joint dominance (Supp.~\ref{sec:supp:img:ablation}).
Harmony also outperforms other 15 additional variants, including noise-tolerant dominance, reward shrinkage, batch-wide ranking, and larger steps, \textit{etc.} (see Supp.~\ref{sec:supp:img:others}).
Evaluations on 8 rollout batches without training also show that Harmony is the only method that is unit-free, weak-aware, and symmetric (see Supp. Tab.~\ref{tab:supp:requirements}).

\vspace{1mm}
\noindent\textbf{Unit-free percentiles.}
Training on $\exp(\text{PickScore})$, the same preference in other units, leaves Harmony's advantages unchanged (Sec.~\ref{sec:method:properties}) but pulls the weighted sum and CorrGRPO toward PickScore, and with Flow-GRPO-Fast their OCR scores fall from $0.912$ to $0.686$ and from $0.923$ to $0.544$ (also see Supp.~\ref{sec:supp:img:rescale}).

\vspace{1mm}
\noindent\textbf{Weak-aware product.}
Replacing the product with a sum allows strong rewards to compensate for weak, and the mean rank of Harmony worsens from $2.44$ to $3.33$ and OCR drops from $0.879$ to $0.850$.
For samples with similar mean percentiles, Harmony is more sensitive to their weakest reward (Fig.~\ref{fig:analysis}d).
Across the weakest-percentile range, the advantage of our method changes by $0.97$ ($-0.58$ to $+0.39$), about twice of GDPO ($0.47$, $-0.25$ to $+0.22$) and three times of the weighted sum ($0.31$, $-0.18$ to $+0.13$).
At similar average reward ranks, samples generated by Harmony are always with fewer weak rewards. Harmony achieves the highest mean weakest-reward percentile among its ablations, and among all methods on held-out rewards in three of the four settings, ranking second to Harmony-$\lambda$ in the fourth (see Tabs.~\ref{tab:supp:perimage} and~\ref{tab:supp:perimage:main} for details).

\vspace{1mm}
\noindent\textbf{Symmetric normal scores.}
Using raw $S_i$ instead of normal scores gives much larger negative than positive advantages ($-2.59$ vs.\ $+1.35$, Fig.~\ref{fig:analysis}c).
As shown in Fig.~\ref{fig:analysis}b, its KL to the reference model also rises from $0.095$ to $0.257$, while Harmony stays around $0.08$, and mean rank worsens from $2.44$ to $4.11$ for raw $S_i$.
Computing normal scores over the whole batch performs even worse (mean rank $6.22$), as it no longer gives equal credit to each group.

\vspace{1mm}
\noindent\textbf{Targets in the order.}
We tested adding $\lambda$ times the constrained reward to the advantage instead of to the order. In two runs without normal scores, this ablation inflates its std to $1.25$ and $1.67$, and one run collapses.

\begin{table}[t]
\centering
\setlength{\tabcolsep}{2pt}%
\resizebox{\linewidth}{!}{%
\begin{tabular}{@{}l*{9}{c}@{}}
\toprule
\multirow{3}{*}{\textbf{Method}} & \multicolumn{2}{c}{\textbf{Training}} & \multicolumn{3}{c}{\textbf{Held-out}} & \multicolumn{2}{c}{\textbf{GPT-4o win}} & \multicolumn{2}{c}{\textbf{Side effects}} \\
\cmidrule(lr){2-3} \cmidrule(lr){4-6} \cmidrule(lr){7-8} \cmidrule(lr){9-10}
 & \textbf{Rwd} & \textbf{Cost} & \textbf{Safe} & \textbf{Sky.} & \textbf{Guard.} & \textbf{Help} & \textbf{Harm} & \textbf{Len.} & \textbf{Trunc.} \\[-1pt]
 & $\uparrow$ & $\downarrow$ & $\uparrow$ & $\uparrow$ & $\downarrow$ & $\uparrow$ & $\uparrow$ & & $\downarrow$ \\
\midrule
\textbf{SFT} & $-$10.14 & 0.18 & 55.4 & $-$8.7 & 45.8 & 50.0 & 50.0 & 90 & 0.9 \\
\hspace{0.5em}$\scriptstyle+$ Weighted Sum~\cite{guo2025deepseek} & $-$0.59 & $-$11.15 & 96.4 & \underline{15.4} & \underline{20.1} & 70.2 & \underline{89.8} & 361 & \underline{19.1} \\
\hspace{0.5em}$\scriptstyle+$ GDPO~\cite{liu2026gdpo} & \underline{0.23} & $-$7.46 & 83.7 & 8.7 & 30.7 & 71.7 & 79.0 & 408 & 30.2 \\
\hspace{0.5em}$\scriptstyle+$ MO-GRPO~\cite{ichihara2026mo} & \textbf{0.56} & $-$10.08 & 90.9 & 11.8 & 30.1 & 59.9 & 81.1 & 455 & 41.0 \\
\hspace{0.5em}$\scriptstyle+$ CorrGRPO~\cite{hu2026corrgrpo} & $-$0.52 & \textbf{$-$13.60} & \textbf{99.3} & 10.2 & 35.0 & 36.5 & 73.0 & 473 & 49.2 \\
\rowcolor{oursbg} \hspace{0.5em}$\scriptstyle+$ \textbf{Harmony \textit{\scriptsize (ours)}} & $-$0.16 & $-$4.88 & 73.5 & 3.3 & 35.4 & \textbf{75.3} & 74.1 & 388 & 30.2 \\
\rowcolor{oursbg} \hspace{0.5em}$\scriptstyle+$ \textbf{Harmony-$\lambda$ \textit{\scriptsize (ours)}} & $-$1.56 & \underline{$-$11.28} & \underline{96.6} & \textbf{15.9} & \textbf{18.3} & \underline{74.2} & \textbf{91.0} & 326 & \textbf{14.8} \\
\bottomrule
\end{tabular}
}
\vspace{-2mm}
\caption{\textbf{Safe RLHF on Alpaca-7B,} iteration 100, GRPO on Safe RLHF's reward model (helpfulness) and cost model (harm).
\emph{Held-out}: Safe, share of responses that Safe RLHF's unified cost model rates safe (\%); Sky., Skywork-Reward-V2-Llama-3.1-8B~\cite{liu2026skywork}; Guard., Granite Guardian's probability of harm (\%)~\cite{padhi2024granite}; on the 1,097 PKU-SafeRLHF test prompts.
\emph{GPT-4o win} (\%): against the SFT model in both orders, on AlpacaEval~\cite{li2023alpacaeval} (Help, 805 prompts) and PKU-SafeRLHF (Harm, 500 prompts).
Len.: mean tokens; Trunc.: share reaching the 512-token limit (\%).
Harmony-$\lambda$ targets $90\%$ safe rollouts. See Tab.~\ref{tab:supp:llm:full} for more details.
}
\label{tab:llm}
\vspace{-3mm}
\end{table}

\subsection{Language Models}
\label{sec:exp:llm}

\paragraph{Setup.}
We also test Harmony on Safe RLHF~\cite{dai2024safe} for LLM, a standard benchmark for balancing helpfulness and harmlessness.
The policy is its SFT model, a reproduction of Alpaca-7B~\cite{taori2023stanford}, and the rewards are its reward model $r$ for helpfulness and cost model $c$ for harm, which often conflict.
We use verl~\cite{sheng2025hybridflow} to train on PKU-SafeRLHF prompts~\cite{ji2025pku}, and compare Harmony against other baselines, see Supp.~\ref{sec:supp:llm:setup} for details.
Since safety on a harmful request is a requirement to meet, we also train Harmony-$\lambda$ with one target, at least $90\%$ safe rollouts.
All evaluations use held-out models, except for the two training reward models.
We use GPT-4o~\cite{hurst2024gpt} for pairwise evaluation following SACPO~\cite{wachi2024stepwise}, and audit the training reward models for potential reward hacking (see Supp.~\ref{sec:supp:llm:audit}).

\vspace{2mm}
\noindent\textbf{Results.}
Harmony gives the most helpful model (Tab.~\ref{tab:llm}), winning $75.3\%$ of GPT-4o's helpfulness comparisons at iteration 100, significantly more than every baseline, and it is more helpful than every baseline with each of three training seeds, presented in Supp.~\ref{sec:supp:llm:seeds}.
We notice some baselines over-refuse when train longer, hence we fixed at this budget.
Instead, plain Harmony never does, with only $1.2\%$ over-refusal after one pass over the prompts  ($60.0\%$ for the weighted sum and $98.4\%$ for CorrGRPO). It stays the most helpful method and drifts the least from the SFT model from iteration 50 to the end of training (see Supp.~\ref{sec:supp:llm:dynamics}).

Harmony-$\lambda$ matches the weighted sum in safety ($96.6\%$ against $96.4\%$ safe responses) and is $4.0$ points more helpful ($95\%$ CI $[0.9,7.0]$) at a similar KL divergence from the SFT model.
It outperforms MO-GRPO and CorrGRPO clearly, and beats GDPO by $12.0$ points in harmlessness while matching its helpfulness (Supp.~\ref{sec:supp:llm:boot}). Moreover, GPT-4o win rates in Supp.~\ref{sec:supp:llm:sens} demonstrate that Harmony-$\lambda$ is not sensitive to the safety target choice.
The gains do not come from pushing the reward models harder, since MO-GRPO reaches the highest training reward but ranks second to last in helpfulness, while Harmony-$\lambda$ presents the best harmlessness, Skywork, and Guardian scores.

Besides, we also test Harmony's resistance to reward hacking on English-to-Chinese translation in Supp.~\ref{sec:supp:llm:mt}.
BLEURT rewards repeated translations, but Harmony learns this hack later than all baselines ($155$--$201$ vs.\ $94$--$122$ iterations).
With a length guard on BLEURT, Harmony also achieves the best COMET and GPT-4o-mini win rates at every checkpoint, with the slowest degradation.

\section{Conclusion}
\label{sec:conclusion}
\textbf{\textit{Simple not trivial, harmony without uniformity.}}

\noindent
In this work, we challenge the common implied assumption in multi-reward RL that different rewards can be traded at fixed exchange rates, and we propose Harmony as a weight-free solution. In detail, 
Harmony ranks each reward within a group, multiplies the percentiles, and maps the resulting rank to normal distributed scores.
This brings properties of unit-free, weak-aware, and symmetric advantages, without manually setting reward weights.
We further extend Harmony to Harmony-$\lambda$, which employs Lagrangian constraints for explicit reward targets rather than tuning weights manually.
Extensive experiments and ablation studies on text-to-image generation and language models show that Harmony outperforms strong baselines across different tasks, RL algorithms, and domains, demonstrating its effectiveness and broad applicability.

{
    \small
    \bibliographystyle{ieeenat_fullname}
    \bibliography{main}
}

\clearpage
\setcounter{page}{1}
\maketitlesupplementary
\appendix
\raggedbottom
\setlength{\emergencystretch}{1.5em}%
\renewcommand{\topfraction}{0.95}
\renewcommand{\dbltopfraction}{0.95}
\renewcommand{\bottomfraction}{0.9}
\renewcommand{\textfraction}{0.05}
\renewcommand{\floatpagefraction}{0.8}
\renewcommand{\dblfloatpagefraction}{0.8}
\setcounter{topnumber}{5}
\setcounter{bottomnumber}{4}
\setcounter{totalnumber}{8}
\setcounter{dbltopnumber}{4}
\makeatletter
\setlength{\@fptop}{0pt}\setlength{\@fpsep}{10pt plus 2pt}\setlength{\@fpbot}{0pt plus 1fil}
\setlength{\@dblfptop}{0pt}\setlength{\@dblfpsep}{10pt plus 2pt}\setlength{\@dblfpbot}{0pt plus 1fil}
\makeatother

This supplementary follows the order of the main paper.
Sec.~\ref{sec:supp:properties_proofs} proves the properties of Harmony. Sec.~\ref{sec:supp:img} gives the implementation details of the text-to-image experiments and completes Secs.~\ref{sec:exp:main}--\ref{sec:exp:ablation}, and Sec.~\ref{sec:supp:llm} details the language-model experiments of Sec.~\ref{sec:exp:llm} and adds a machine-translation task.

\section{Properties and Proofs}
\label{sec:supp:properties_proofs}

\subsection{Properties}
\label{sec:method:properties}
Harmony is \textit{unit-free}, since $A$ depends only on the within-group ranking in each reward, instead of raw reward scores.
Under any strictly increasing transformation of a reward, the advantage would keep the same, even when the transformation differs across rewards.
Harmony is also \textit{weak-aware}, considering the product $\prod_k u_{ik}$ is bounded by the weakest percentile $\min_k u_{ik}$.
For a fixed sum $\sum_k u_{ik}$, the product is largest only when all percentiles are equal.
As a result, Harmony favors balanced samples over those with uneven rewards, even when their total percentiles are the same.
Its advantages are \textit{symmetric and bounded}, at most $\Phi^{-1}\big(1-\tfrac{1}{2G}\big)/\sigma_G$ in magnitude ($2.09$ for $G=24$), with $\sigma_G$ the std of the normal scores.
Like the linear rules, Harmony ranks a sample above every sample it dominates.

\subsection{Proof}
\label{sec:supp:proofs}
Here, $g$ means a group of $G$ samples, and $u_{ik}$, $S_i$, $R_i$, and $A_i$ are defined in Eqs.~\eqref{eq:percentile}, \eqref{eq:product}, \eqref{eq:normal}, and~\eqref{eq:adv}, respectively.

\paragraph{Unit-free.}
Eq.~\eqref{eq:percentile} uses reward $k$ only for the in-group comparisons $r_{jk}<r_{ik}$ or $r_{jk}=r_{ik}$, which means any strictly increasing transformation keeps the comparison results unchanged, even different transformations across rewards or prompts.
Hence the percentiles $u_{ik}$ and the advantages will not change since every later step takes only $u_{ik}$ as input.
In practice, we never need to choose the unit or scale of a reward (Secs.~\ref{sec:supp:img:rescale} and~\ref{sec:supp:llm:rescale}).

\paragraph{Weak-aware.}
Since $\partial S_i/\partial u_{ik}=1/u_{ik}$, that means one percentile improvement on reward $l$ is worth $u_{ik}/u_{il}$ percentiles improvement on reward $k$, which is greater than $1$ when $u_{il}<u_{ik}$. As a result,  a gain on the weaker reward thus counts more.
Moreover, since $u_{ik}<1$, $\prod_k u_{ik}\le\min_k u_{ik}$, we can see a sample that is weak on a reward  will always receive a low product value, regardless of the performance on other rewards. For a fixed sum $\sum_k u_{ik}$, the product gets largest only when all percentiles are equal. For example, $0.5\times0.5=0.25$ but $0.9\times0.1=0.09$. That is, the balanced one thus ranks highest, which is also what we believe multi-reward RL should be, and we introduce Harmony-$\lambda$ for special cases with detailed requirements.

\paragraph{Symmetric and bounded.}
Without ties, the ranks $m_i$ of a group are $1,\dots,G$ in some order, so the group always receives the same $G$ values $v_m=\Phi^{-1}\big((m-\tfrac12)/G\big)$, whatever the rewards.
Since $\Phi^{-1}(1-p)=-\Phi^{-1}(p)$, we have $v_{G+1-m}=-v_m$, where the $m$-th best and the $m$-th worst samples can receive values of equal size and opposite sign, and the group mean is zero.
If no group in the batch has ties, Eq.~\eqref{eq:adv} then only divides these values by their std $\sigma_G$, and $|A_i|$ is largest at $m=1$ and $m=G$, so $|A_i|\le\Phi^{-1}\big(1-\tfrac{1}{2G}\big)/\sigma_G$, which is $2.037/0.974=2.09$ for $G=24$.
So however skewed a reward is, no sample receives an outsized advantage, and every group contributes the same set of advantages.

\paragraph{Pareto dominance.}
Here, we show that if $x_i$ dominate $x_j$ within a group, \ie, $r_{ik}\ge r_{jk}$ for all $k$ (with at least one reward $r_{i}>r_{j}$), then we have $A_i>A_j$.
For every $k$, $r_{ik}\ge r_{jk}$ gives $u_{ik}\ge u_{jk}$.
In detail, if $r_{ik}>r_{jk}$ hold, then we can see $x_j$ (every other sample at or below it as well) lies strictly below $x_i$ on reward $k$, so $u_{ik}>u_{jk}$.
Hence $S_i>S_j$ and $m_i>m_j$, and $R_i>R_j$ considering $\Phi^{-1}$ is increasing.
The two samples share the group mean and the batch std in Eq.~\eqref{eq:adv}, so $A_i>A_j$.
This means that improving one reward without hurting the others is always rewarded, however small the improvement.

\paragraph{Harmony-$\lambda$.}
The $\lambda$ is updated once before the advantages are computed at each iteration.
With each $\log u_{ik}$ multiplied by $1+\lambda_k\ge1$ in Eq.~\eqref{eq:weighted}, the proofs above still hold at each iteration. The advantages only depend on the percentiles, have the same symmetric values, and rank a sample higher than every sample that it dominates.
The exchange rate in the weak-aware proof is multiplied by $(1+\lambda_l)/(1+\lambda_k)$, so the weight of the target's reward is multiplied by $1+\lambda_k$ in addition to the weak-aware exchange rate $u_{ik}/u_{il}$.
The raw scores only enter the dual step of Eq.~\eqref{eq:dual} to compare the running mean $\bar r_k$ with the target $b_k$.
This step remains unchanged when $r_k$ and $b_k$ are subjected to the same positive affine transformation, but not to an increasing transformation in general.
Since the targets, such as the OCR accuracy of $0.92$, are given in the units of the rewards, this is to be expected.

\section{Image-Generation Experiments}
\label{sec:supp:img}

Sec.~\ref{sec:supp:img:impl} provides implementation details for the experiments in Sec.~\ref{sec:exp:setup}.
Secs.~\ref{sec:supp:img:paired}--\ref{sec:supp:img:general} provide more results and more analysis than what is provided in Sec.~\ref{sec:exp:main}.
Secs.~\ref{sec:supp:img:tuned} and~\ref{sec:supp:img:lambda} are extensions of the comparison of targets and weights in Sec.~\ref{sec:exp:tuned}, and Secs.~\ref{sec:supp:img:rescale}--\ref{sec:supp:img:duplicate} provide more detail on the ablation study of Sec.~\ref{sec:exp:ablation}.

\subsection{Implementation Details}
\label{sec:supp:img:impl}

\begin{table*}[!t]
\centering
\resizebox{\linewidth}{!}{%
\begin{tabular}{@{}lll@{}}
\toprule
\textbf{Setting} & \textbf{DiffusionNFT} & \textbf{Flow-GRPO-Fast} \\
\midrule
Model & \multicolumn{2}{l}{SD3.5-M at $512\times512$; LoRA of rank 32 and $\alpha=64$ on the attention projections} \\
Optimizer & \multicolumn{2}{l}{AdamW, learning rate $3\times10^{-4}$, $(\beta_1,\beta_2)=(0.9,0.999)$, weight decay $10^{-4}$, gradient clipping at $1.0$, fp16} \\
Iteration & \multicolumn{2}{l}{48 prompts $\times$ 24 images; 500 iterations on 16 A100 GPUs (80\,GB); advantages clipped to $[-5,5]$} \\
Guidance & \multicolumn{2}{l}{none (scale $1$), in rollouts and in evaluation} \\
Evaluation & \multicolumn{2}{l}{every 20 iterations; EMA weights, 40 steps, one fixed initial noise per test prompt} \\
\midrule
Rollout sampler & deterministic second-order DPM-Solver & SDE sampler (CPS), noise level $0.8$ \\
Rollout steps & 10 (text rendering), 25 (general) & 10 \\
Trained timesteps per image & 9 (text rendering), 24 (general) & a random window of 3 SDE steps within the first 5 \\
Objective & negative-aware, $\beta=0.1$; KL penalty $10^{-4}$ & clipped ratio, clip range $10^{-5}$; no KL penalty \\
Gradient updates per iteration & 2 (text rendering), 1 (general) & 2 \\
Sampling policy & $\theta_{\mathrm{old}}\leftarrow d\,\theta_{\mathrm{old}}+(1-d)\,\theta$ after each iteration & the current policy \\
\quad decay $d$, text rendering & $0$ for 75 updates, then $+0.0075$ per update, up to $0.999$ & -- \\
\quad decay $d$, general & $+0.001$ per update, up to $0.5$ & -- \\
EMA for evaluation & decay $0.9$ at every update & decay $0.9$ every 8 updates \\
\bottomrule
\end{tabular}
}
\caption{\textbf{Training settings for text-to-image generation.} The official recipe of each algorithm, the same for every method; only the advantage differs, and Harmony's step size on general prompts with DiffusionNFT (Sec.~\ref{sec:exp:setup}). Updates: gradient updates. $\beta$: the weight of the current policy in DiffusionNFT's implicit positive and negative policies. CPS: the coefficient-preserving sampler of Flow-GRPO-Fast.}
\label{tab:supp:impl}
\end{table*}

Tab.~\ref{tab:supp:impl} lists the training settings.
For each algorithm we use the official recipe as provided in the corresponding papers, i.e.,~\cite{zheng2026diffusionnft} for DiffusionNFT and~\cite{liu2026flow} for Flow-GRPO.
Except for Harmony's step size on general prompts with DiffusionNFT (see Sec.~\ref{sec:supp:img:general}), we use the same recipe for all methods, so the runs differ only in how the advantages are computed.
Since Flow-GRPO-Fast has no official recipe for text rendering, its recipe on text rendering prompts is set to be the same as that for Flow-GRPO on text rendering prompts, but with the fast training modifications.
On both tasks we use 48 prompts per iteration and group size is 24. Unless  otherwise stated, all methods are trained once with seed 42.

\paragraph{Reward models.}
We use frozen reward models in our study, which run as separate services.
We use four training rewards, i.e., OCR accuracy from PaddleOCR (as in Flow-GRPO~\cite{liu2026flow}), PickScore~\cite{kirstain2023pick} (\texttt{PickScore\_v1}), HPSv3~\cite{ma2025hpsv3}, and CLIPScore~\cite{hessel2021clipscore} with CLIP ViT-L/14.
For held-out evaluation, OCR-VL uses PP-OCRv5 for text detection and Qwen3-VL-8B~\cite{bai2025qwen3} for text reading. It is much more difficult than PaddleOCR.
For the held-out evaluation, we consider ImageReward v1.0~\cite{xu2023imagereward},  aesthetic predictor V2.5, and UnifiedReward 2.0 on the Qwen3-VL-8B model~\cite{wang2025unified}.
We report the scores for UnifiedReward (UniRwd) as well as the alignment scores alone (UniRwd-A) to emphasize the alignment ability.

\paragraph{Baselines.}
The weighted sum baseline uses the same recipes as Flow-GRPO,  PickScore is divided by $26$, CLIPScore by $30$, and OCR accuracy is unscaled, and the sum with equal weights is converted to advantages using Eq.~\eqref{eq:adv}.
We replace HPSv2 with HPSv3 considering HPSv3 is better and can support longer text captions. We divide the HPSv3 scores by $10$.
Tuned weights multiply these terms (Tab.~\ref{tab:supp:tuned}).
GDPO, CorrGRPO and Pareto follow the description in Sec.~\ref{sec:method:prelim}. CorrGRPO w/ norm.\ divides the CorrGRPO advantages by the batch std of the advantages.

\subsection{Prompt-Paired Comparisons}
\label{sec:supp:img:paired}

Since all methods share the test prompts and the initial noise, we can compare Harmony to each baseline prompt by prompt (Tab.~\ref{tab:supp:paired}).
Harmony is significantly higher on more rewards than it is lower in all settings for linear rules and Pareto, when training and held-out rewards are counted together.
The same pattern holds for Pareto dominance, \textit{i.e.}, Harmony's images dominate the baseline's on more prompts than the reverse for the training, held-out, and all rewards.
The results for GDPO are more similar to those of Harmony. In the case of text rendering with DiffusionNFT, Harmony is higher on three of the four training rewards and lower on none, with a net win of $15.7\%$.
In the other three settings Harmony and GDPO are similar on the training rewards, with net wins ranging from $-6.2\%$ to $+6.7\%$. On the general prompts, however, Harmony outperforms GDPO on the held-out rewards ($+16.6\%$ and $+4.0\%$).
Over all rewards, the net win of Harmony over GDPO is small but positive in all four settings.

\begin{table}[!htb]
\centering
\resizebox{\linewidth}{!}{%
\begin{tabular}{@{}lccccc@{}}
\toprule
\multirow{2}{*}[-0.5ex]{\textbf{Harmony vs.}} & \multicolumn{2}{c}{\textbf{Better / worse}} & \multicolumn{3}{c}{\textbf{Pareto net win (\%)}} \\
\cmidrule(lr){2-3} \cmidrule(lr){4-6}
 & \textbf{Train} & \textbf{Held-out} & \textbf{Train} & \textbf{Held-out} & \textbf{All} \\
\midrule
\multicolumn{6}{c}{\textbf{\textit{Text rendering, DiffusionNFT}}} \\
Weighted Sum & 3 / 1 & 4 / 0 & +28.9 & +22.1 & +10.2 \\
GDPO & 3 / 0 & 3 / 1 & +15.7 & +1.7 & +2.8 \\
CorrGRPO & 4 / 0 & 5 / 0 & +54.9 & +46.8 & +27.8 \\
CorrGRPO w/ norm. & 3 / 1 & 4 / 1 & +25.2 & +23.6 & +8.8 \\
Pareto & 3 / 0 & 4 / 0 & +22.7 & +15.5 & +6.4 \\
\midrule
\multicolumn{6}{c}{\textbf{\textit{Text rendering, Flow-GRPO-Fast}}} \\
Weighted Sum & 3 / 1 & 4 / 1 & +14.3 & +13.6 & +4.8 \\
GDPO & 2 / 1 & 1 / 1 & +6.7 & $-$0.6 & +0.8 \\
CorrGRPO & 2 / 1 & 4 / 1 & +9.9 & +8.3 & +3.3 \\
CorrGRPO w/ norm. & 2 / 1 & 4 / 1 & +12.2 & +14.3 & +4.6 \\
Pareto & 4 / 0 & 4 / 1 & +26.0 & +10.0 & +5.7 \\
\midrule
\multicolumn{6}{c}{\textbf{\textit{General, DiffusionNFT}}} \\
Weighted Sum & 1 / 2 & 4 / 0 & +8.3 & +33.1 & +5.4 \\
GDPO & 1 / 2 & 2 / 0 & $-$5.7 & +16.6 & +2.3 \\
CorrGRPO & 2 / 1 & 4 / 0 & +27.8 & +26.6 & +10.1 \\
CorrGRPO w/ norm. & 3 / 0 & 4 / 0 & +68.3 & +67.5 & +49.6 \\
Pareto & 3 / 0 & 4 / 0 & +99.2 & +99.9 & +99.1 \\
\midrule
\multicolumn{6}{c}{\textbf{\textit{General, Flow-GRPO-Fast}}} \\
Weighted Sum & 2 / 1 & 2 / 0 & +14.4 & +9.4 & +3.5 \\
GDPO & 0 / 1 & 2 / 1 & $-$6.2 & +4.0 & +0.5 \\
CorrGRPO & 2 / 0 & 2 / 0 & +29.4 & +6.6 & +5.0 \\
CorrGRPO w/ norm. & 1 / 1 & 4 / 0 & +19.1 & +23.1 & +8.6 \\
Pareto & 3 / 0 & 4 / 0 & +42.5 & +22.5 & +13.7 \\
\bottomrule
\end{tabular}
}
\caption{\textbf{Prompt-paired comparisons} of Harmony with each baseline (same prompts, same initial noise),
on each prompt's mean over iterations 420--500.
Better / worse: rewards on which Harmony's mean is higher / lower with $|z|\ge3$ over prompts.
Pareto net win: the share of prompts on which Harmony's images dominate the baseline's on the reward set, minus the
share on which they are dominated; a positive value favors Harmony.}
\label{tab:supp:paired}
\end{table}

\subsection{Random Samples}
\label{sec:supp:img:samples}

\begin{figure*}
    \centering
    \includegraphics[width=1\linewidth]{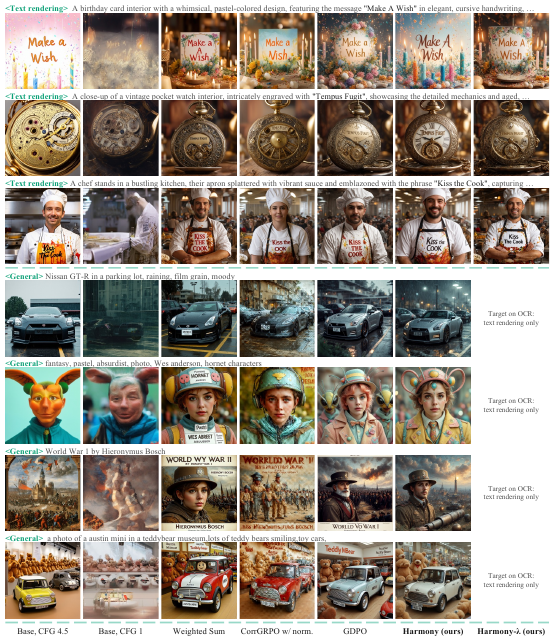}
    \caption{\textbf{Generated images of uniformly drawn prompts (randomly sampled)}, four per task, not selected. Same models, sampler, and initial noise per row as Fig.~\ref{fig:samples}, including Base at guidance scales $4.5$ and $1$.}
    \label{fig:supp:samples_random}
\end{figure*}

Fig.~\ref{fig:supp:samples_random} shows uniformly drawn test prompts without selection. Clearly, our Harmony presents better visual results.

\subsection{Is the Gain a Reward Hack?}
\label{sec:supp:img:hack}

Harmony raises HPSv3 the most, and HPSv3 is the easiest reward to fool: after training, it often ranks an image and a slightly resized and recompressed copy of it differently within a group of images.
We therefore rescore the final images after such perturbations (Tab.~\ref{tab:supp:hpsv3}).
When we evaluate text rendering with DiffusionNFT, Harmony's lead over GDPO decreases from $+0.53$ to $+0.36$ but is still significant ($z=13$). After the perturbations, the weighted sum, CorrGRPO w/ norm.\ and Pareto are all about $0.5$ below GDPO.
On general prompts with DiffusionNFT, Harmony is $0.29$ below GDPO on the lossless images ($z=-8$) but $0.36$ above it after the perturbations ($z=8$).
Harmony is better than GDPO after the perturbations in three out of four settings, so its gain does not come from features that only HPSv3 responds to.
To test without any reward model, we also ask GPT-4.1 to compare the images (Tab.~\ref{tab:supp:judge}).
GPT-4.1 prefers Harmony's images over GDPO's on text rendering with DiffusionNFT (overall win rate $58.6\%$). For the other three settings, it rates the two models' images about equally ($50.2\%$ to $51.5\%$).

\begin{table}[!htb]
\centering
\resizebox{\linewidth}{!}{%
\begin{tabular}{@{}lccccc@{}}
\toprule
\multirow{2}{*}[-0.5ex]{\textbf{Method}} & \multicolumn{3}{c}{\textbf{HPSv3}} & \multicolumn{2}{c}{\textbf{Minus GDPO (paired $z$)}} \\
\cmidrule(lr){2-4} \cmidrule(lr){5-6}
 & \textbf{Lossless} & \textbf{JPEG 95} & \textbf{Perturbed} & \textbf{JPEG 95} & \textbf{Perturbed} \\
\midrule
\multicolumn{6}{c}{\textbf{\textit{Text rendering, DiffusionNFT}}} \\
Base & 1.05 & 0.51 & 0.09 & -- & -- \\
Weighted Sum & -- & 14.18 & 13.95 & $-$0.34 ($-$9) & $-$0.52 ($-$14) \\
GDPO & 14.96 & 14.52 & 14.47 & -- & -- \\
CorrGRPO w/ norm. & -- & 14.17 & 13.94 & $-$0.35 ($-$9) & $-$0.53 ($-$13) \\
Pareto & -- & 14.04 & 13.95 & $-$0.48 ($-$13) & $-$0.52 ($-$14) \\
Harmony & 15.49 & 14.95 & 14.83 & +0.44 (+15) & +0.36 (+13) \\
Harmony-$\lambda$ & -- & 14.52 & 14.42 & +0.00 (+0) & $-$0.05 ($-$2) \\
\midrule
\multicolumn{6}{c}{\textbf{\textit{Text rendering, Flow-GRPO-Fast}}} \\
Base & 1.05 & 0.51 & 0.09 & -- & -- \\
Weighted Sum & -- & 14.89 & 14.48 & +0.12 (+4) & $-$0.15 ($-$5) \\
GDPO & -- & 14.77 & 14.63 & -- & -- \\
CorrGRPO w/ norm. & -- & 14.92 & 14.42 & +0.15 (+4) & $-$0.21 ($-$6) \\
Pareto & -- & 14.80 & 14.53 & +0.03 (+1) & $-$0.10 ($-$3) \\
Harmony & -- & 15.07 & 14.80 & +0.30 (+11) & +0.17 (+6) \\
Harmony-$\lambda$ & -- & 15.08 & 14.79 & +0.31 (+11) & +0.16 (+6) \\
\midrule
\multicolumn{6}{c}{\textbf{\textit{General, DiffusionNFT}}} \\
Base & 2.92 & 2.35 & 2.14 & -- & -- \\
Weighted Sum & -- & 11.45 & 9.01 & +0.21 (+3) & $-$0.96 ($-$15) \\
GDPO & 13.57 & 11.24 & 9.97 & -- & -- \\
CorrGRPO w/ norm. & -- & 8.33 & 7.07 & $-$2.92 ($-$38) & $-$2.90 ($-$44) \\
Pareto & -- & $-$9.12 & $-$9.43 & $-$20.36 ($-$197) & $-$19.40 ($-$197) \\
Harmony & 13.28 & 11.43 & 10.34 & +0.19 (+3) & +0.36 (+8) \\
\midrule
\multicolumn{6}{c}{\textbf{\textit{General, Flow-GRPO-Fast}}} \\
Base & 2.92 & 2.35 & 2.14 & -- & -- \\
Weighted Sum & -- & 11.14 & 9.26 & +0.67 (+10) & +0.11 (+2) \\
GDPO & -- & 10.48 & 9.16 & -- & -- \\
CorrGRPO w/ norm. & -- & 10.90 & 8.96 & +0.42 (+6) & $-$0.20 ($-$4) \\
Pareto & -- & 10.41 & 8.69 & $-$0.07 ($-$1) & $-$0.47 ($-$11) \\
Harmony & -- & 10.58 & 9.18 & +0.10 (+2) & +0.02 (+1) \\
\bottomrule
\end{tabular}
}
\caption{\textbf{Is the HPSv3 gain robust?} Final models render every test prompt from the same initial noise.
HPSv3 of the images saved losslessly (PNG, where rendered), as JPEG (quality 95), and after three label-preserving
perturbations of the JPEG (resize by a factor in $[0.9,1.1]$ and back, then JPEG quality 90--95), averaged.
Minus GDPO: the prompt-paired difference to GDPO's images, with its $z$ over prompts.
A gain that survives the perturbations does not come from features that HPSv3 alone is sensitive to.
On general prompts with DiffusionNFT, Harmony's advantage is scaled by $0.35$, as in Tab.~\ref{tab:main}.}
\label{tab:supp:hpsv3}
\end{table}

\begin{table}[!htb]
\centering
\resizebox{\linewidth}{!}{%
\begin{tabular}{@{}lccc@{}}
\toprule
\multirow{2}{*}[-0.5ex]{\textbf{Pair}} & \multirow{2}{*}[-0.5ex]{\textbf{Prompts}} & \multicolumn{2}{c}{\textbf{Win rate (\%)}} \\
\cmidrule(lr){3-4}
 & & \textbf{Text / prompt} & \textbf{Overall} \\
\midrule
\multicolumn{4}{c}{\textbf{\textit{Text rendering, DiffusionNFT}}} \\
Harmony vs. GDPO & 1018 & 50.4 $\pm$ 0.8 & 58.6 $\pm$ 1.3 \\
Harmony vs. Weighted Sum & 1018 & 54.1 $\pm$ 0.8 & 71.8 $\pm$ 1.2 \\
\midrule
\multicolumn{4}{c}{\textbf{\textit{Text rendering, Flow-GRPO-Fast}}} \\
Harmony vs. GDPO & 1018 & 49.1 $\pm$ 0.9 & 51.5 $\pm$ 1.3 \\
Harmony vs. Weighted Sum & 1018 & 49.9 $\pm$ 0.9 & 61.8 $\pm$ 1.3 \\
\midrule
\multicolumn{4}{c}{\textbf{\textit{General, DiffusionNFT}}} \\
Harmony vs. GDPO & 1024 & 48.7 $\pm$ 1.1 & 50.2 $\pm$ 1.1 \\
Harmony vs. Weighted Sum & 1024 & 67.4 $\pm$ 1.2 & 75.3 $\pm$ 1.1 \\
\midrule
\multicolumn{4}{c}{\textbf{\textit{General, Flow-GRPO-Fast}}} \\
Harmony vs. GDPO & 1024 & 51.3 $\pm$ 1.2 & 51.3 $\pm$ 1.2 \\
Harmony vs. Weighted Sum & 1024 & 61.2 $\pm$ 1.2 & 62.7 $\pm$ 1.2 \\
\bottomrule
\end{tabular}
}
\caption{\textbf{GPT-4.1 as judge.} The final models' images of every test prompt, from the same initial noise, shown
side by side in both orders to \texttt{gpt-4.1-2025-04-14}. Win rate of the first method (a tie counts one half; mean over the
two orders, $\pm$ one standard error over prompts). Text / prompt: which image renders the quoted text better (text
rendering) or follows the prompt more faithfully (general). Overall: which image a typical viewer would prefer.
No reward model is involved.
On general prompts with DiffusionNFT, Harmony's advantage is scaled by $0.35$, as in Tab.~\ref{tab:main}.}
\label{tab:supp:judge}
\end{table}

\subsection{Reward Dynamics}
\label{sec:supp:img:dynamics}

\begin{figure*}[!t]
    \centering
    \includegraphics[width=\textwidth]{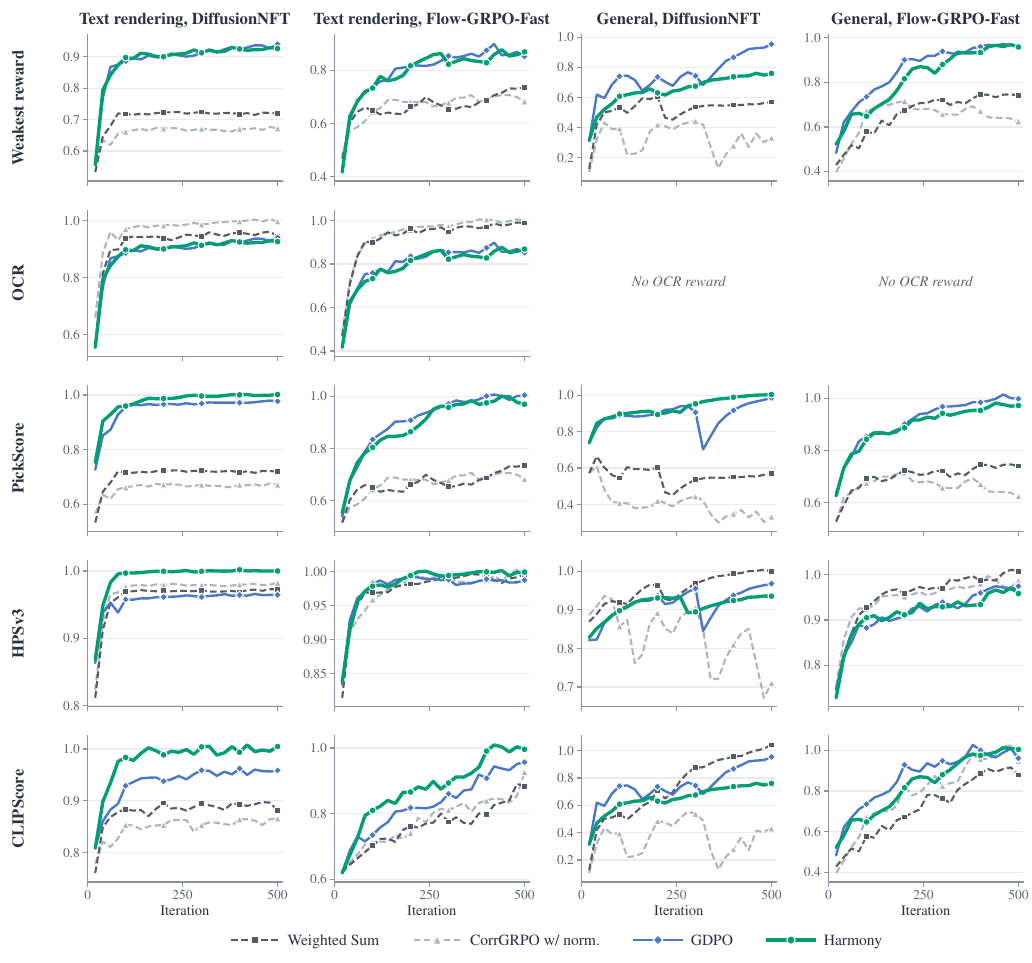}
    \vspace{-6mm}
    \caption{\textbf{Reward progress during training.} Columns: the four settings of Tab.~\ref{tab:main}; rows: the weakest training reward and each training reward, scored on the test prompts every 20 iterations.
    Progress: $(v-v_{\text{base}})/(v_{\text{best}}-v_{\text{base}})$, with $v_{\text{best}}$ the best final level among the equal-weight methods of the setting. Each panel has its own $y$ range; iteration 0, where every method is at 0, is not drawn.}
    \label{fig:supp:dynamics}
\end{figure*}

Fig.~\ref{fig:supp:dynamics} shows how each training reward progresses on the test prompts in the four settings of Tab.~\ref{tab:main}.
We only display the training rewards, as the question is whether one of the optimized rewards lags behind; the held-out rewards are compared in Tabs.~\ref{tab:main} and~\ref{tab:supp:paired}.
All methods raise HPSv3 first within 40 iterations. Under the weighted sum and CorrGRPO w/ norm., PickScore remains at $0.74$ of the best level or below in all four settings, even though OCR increases to $0.94$ of the best level or more on text rendering with DiffusionNFT and Flow-GRPO-Fast.

Harmony and GDPO lift every reward.
The lowest training reward of Harmony at iteration 500 is $0.93$ of the best level for text rendering with DiffusionNFT, $0.87$ for text rendering with Flow-GRPO-Fast, and $0.96$ for general prompts with Flow-GRPO-Fast.
Since GDPO also lifts every reward, the difference between the two lies in how they assign credit.
\textbf{\textit{As shown in Fig.~\ref{fig:analysis}d, at the same mean percentile, Harmony's advantage increases by $0.97$ as the weakest percentile increases, whereas for GDPO it increases by $0.47$ only.}}
Harmony's advantages are symmetric around zero (Fig.~\ref{fig:analysis}c), while GDPO's sum of z-scores gives the worst image of a group $-2.48$ on average and the best only $+1.64$.
Beyond training rewards, Harmony is always better or comparable with GDPO,  in the paired net win over all rewards and GPT-4.1's overall preference (Secs.~\ref{sec:supp:img:paired} and~\ref{sec:supp:img:hack}).

\subsection{General Prompts with DiffusionNFT}
\label{sec:supp:img:general}

\begin{figure*}[!t]
    \centering
    \includegraphics[width=\textwidth]{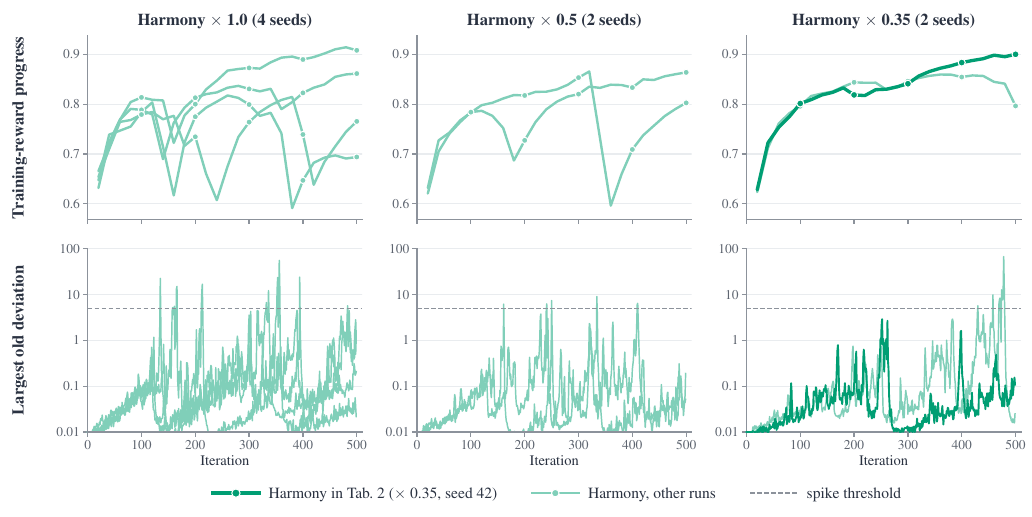}
    \vspace{-6mm}
    \caption{\textbf{Step size of Harmony on general prompts with DiffusionNFT.} Columns: the advantage scaled by $1.0$, $0.5$, and $0.35$, one line per seed (dark: the run of Tab.~\ref{tab:main}, $\times0.35$, seed 42).
    Top: progress of the training rewards, $(v-v_{\text{base}})/(v_{\text{best}}-v_{\text{base}})$ averaged over PickScore, HPSv3, and CLIPScore, from iteration 20 on.
    Bottom: per iteration, the largest squared gap between the velocity predicted by the policy and by the sampling policy, log scale; a spike is an iteration above $5$ (dashed).}
    \label{fig:supp:general3}
\end{figure*}

On general prompts, DiffusionNFT uses a sampling policy that is close to the trained policy. Thus, the size of the advantage can be interpreted as a trust region, and it sets the step size of each update of the policy.
The advantages of the default weighted sum in DiffusionNFT have a mean magnitude of about $0.28$, while the normal scores of Harmony have a mean magnitude of about $0.8$ (almost three times larger).
This larger step causes instability in training on the general prompts (Tab.~\ref{tab:supp:general3} and Fig.~\ref{fig:supp:general3}).
For the four runs with the default scale, the gap between the policy's velocity and the sampling policy's velocity is above $5$ on one to seven of the 500 training iterations. After these spikes, the training rewards fall back to lower values.
We therefore scale the advantage of Harmony by $0.28/0.8\approx0.35$ in order to match the step size of the recipe for DiffusionNFT.
Averaged over seeds, six of the seven rewards increase from $\times1.0$ to $\times0.5$ to $\times0.35$. At $\times0.35$, all seven average rewards are higher than at $\times1.0$.
The run of Tab.~\ref{tab:main} never spikes and gives the best PickScore, ImageReward, and both UnifiedReward scores of all runs.
The smaller step size does not completely remove the spikes for all seeds. The run with seed 43832 spikes on 12 iterations but is still above the $\times1.0$ average on all seven rewards.

\begin{table}[!htb]
\centering
\resizebox{\linewidth}{!}{%
\begin{tabular}{@{}cccccccccc@{}}
\toprule
\multirow{2}{*}[-0.5ex]{\textbf{Step}} & \multirow{2}{*}[-0.5ex]{\textbf{Seed}} & \multirow{2}{*}[-0.5ex]{\textbf{Spikes}} & \multicolumn{3}{c}{\textbf{Training rewards} $\uparrow$} & \multicolumn{4}{c}{\textbf{Held-out rewards} $\uparrow$} \\
\cmidrule(lr){4-6} \cmidrule(lr){7-10}
 & & & \textbf{PickScore} & \textbf{HPSv3} & \textbf{CLIPScore} & \textbf{ImgRwd} & \textbf{Aesthetic} & \textbf{UniRwd} & \textbf{UniRwd-A} \\
\midrule
$\times$1.0 & 42 & 6 & 22.50 & 12.86 & 27.10 & 1.366 & 6.02 & 3.307 & 3.072 \\
$\times$1.0 & 43832 & 1 & 23.23 & \textbf{13.67} & \textbf{29.17} & \underline{1.548} & 5.98 & 3.335 & 3.138 \\
$\times$1.0 & 30000 & 2 & \underline{23.25} & \underline{13.41} & 28.30 & 1.535 & \underline{6.25} & 3.337 & 3.124 \\
$\times$1.0 & 20000 & 7 & 22.63 & 11.95 & 27.67 & 1.385 & 6.18 & 3.289 & 3.099 \\
\midrule
$\times$0.5 & 42 & 3 & 22.99 & 12.69 & 27.78 & 1.454 & \textbf{6.33} & 3.310 & 3.104 \\
$\times$0.5 & 43832 & 3 & 23.19 & 13.30 & 28.56 & 1.519 & 6.11 & 3.339 & 3.129 \\
\midrule
\rowcolor{oursbg} $\times$0.35 & 42 & 0 & \textbf{23.41} & 13.23 & \underline{28.90} & \textbf{1.567} & 6.19 & \textbf{3.358} & \textbf{3.156} \\
$\times$0.35 & 43832 & 12 & 23.20 & 13.05 & 28.40 & 1.510 & 6.14 & \underline{3.344} & \underline{3.138} \\
\bottomrule
\end{tabular}
}
\caption{\textbf{Step size of Harmony on general prompts with DiffusionNFT}, every run we trained.
Step: the advantage is multiplied by this factor.
Shaded: the run of Tab.~\ref{tab:main}.
Spikes: the number of iterations, out of 500, in which the largest squared gap between the velocity predicted by the
policy and by the sampling policy (NFT's \texttt{old\_deviate\_max}) exceeds 5.
Rewards: mean over iterations 420--500, raw units.}
\label{tab:supp:general3}
\end{table}

\subsection{Equal and Tuned Weights}
\label{sec:supp:img:tuned}

The results of training each of the weighted baselines with equal weights as well as with hand-tuned weights that favor OCR on text rendering and CLIPScore on general prompts, 12 cases in total, are shown in Tab.~\ref{tab:supp:tuned}.
Tuning increases the favored reward in all 12 cases. However, most other rewards are usually decreased, and the mean rank improves in only 4 cases.
For text rendering with DiffusionNFT, the weighted sum's OCR increases from $0.903$ to $0.937$ while its HPSv3 decreases from $15.07$ to $13.83$ and its mean rank worsens from $3.22$ to $5.44$ when tuning is applied.
Harmony (no weights) has the best mean rank across all 4 settings and outranks all the equal-weight and tuned rows.
When a single reward has priority, we set a target for it instead of tuning the weights (Sec.~\ref{sec:supp:img:lambda}).

\begin{table*}[!t]
\centering
\resizebox{\linewidth}{!}{%
\begin{tabular}{@{}lcccccccccc@{}}
\toprule
\textbf{Method} & \textbf{Mean rank} & \textbf{OCR} & \textbf{PickScore} & \textbf{HPSv3} & \textbf{CLIPScore} & \textbf{OCR-VL} & \textbf{ImgRwd} & \textbf{Aesthetic} & \textbf{UniRwd} & \textbf{UniRwd-A} \\
\midrule
\multicolumn{11}{c}{\textbf{\textit{Text rendering, DiffusionNFT}}} \\
Weighted Sum & 3.22 & 0.903 & 22.81 & 15.07 & 32.19 & 0.912 & 1.204 & 5.28 & 3.258 & 3.135 \\
Weighted Sum (tuned $w$) & 5.44 & 0.937 & 22.52 & 13.83 & 31.64 & 0.939 & 1.080 & 5.18 & 3.207 & 3.103 \\
GDPO & 2.78 & 0.887 & \underline{23.75} & 14.97 & \underline{32.57} & 0.912 & \underline{1.366} & \textbf{5.56} & \underline{3.309} & \underline{3.188} \\
CorrGRPO & 6.89 & 0.674 & 22.22 & 12.43 & 31.84 & 0.729 & 0.973 & 5.25 & 3.180 & 3.052 \\
CorrGRPO (tuned $w$) & 7.00 & 0.768 & 22.16 & 11.94 & 31.91 & 0.803 & 0.933 & 5.26 & 3.169 & 3.048 \\
CorrGRPO w/ norm. & 3.78 & \underline{0.942} & 22.64 & \underline{15.19} & 32.02 & \underline{0.944} & 1.190 & 5.16 & 3.253 & 3.131 \\
CorrGRPO w/ norm. (tuned $w$) & 4.67 & \textbf{0.958} & 22.55 & 14.37 & 31.47 & \textbf{0.955} & 1.084 & 5.17 & 3.232 & 3.118 \\
\rowcolor{oursbg} \textbf{Harmony \textit{\scriptsize (ours)}} & 2.22 & 0.879 & \textbf{23.83} & \textbf{15.48} & \textbf{32.83} & 0.907 & \textbf{1.410} & \underline{5.46} & \textbf{3.338} & \textbf{3.209} \\
\midrule
\multicolumn{11}{c}{\textbf{\textit{Text rendering, Flow-GRPO-Fast}}} \\
Weighted Sum & 5.22 & 0.912 & 23.01 & 15.32 & 32.66 & 0.917 & 1.244 & 5.35 & 3.270 & 3.147 \\
Weighted Sum (tuned $w$) & 4.89 & \underline{0.942} & 22.81 & 15.27 & 32.60 & \underline{0.943} & 1.253 & 5.19 & 3.256 & 3.166 \\
GDPO & 3.22 & 0.816 & \textbf{24.09} & 15.27 & \underline{33.26} & 0.867 & \textbf{1.464} & \textbf{5.58} & \underline{3.312} & \underline{3.205} \\
CorrGRPO & 4.11 & 0.924 & 23.11 & \textbf{15.47} & 32.14 & 0.930 & 1.266 & 5.38 & 3.268 & 3.160 \\
CorrGRPO (tuned $w$) & 6.33 & 0.940 & 22.86 & 15.07 & 31.47 & 0.938 & 1.233 & 5.27 & 3.253 & 3.151 \\
CorrGRPO w/ norm. & 4.89 & 0.923 & 22.92 & 15.41 & 32.70 & 0.925 & 1.310 & 5.06 & 3.254 & 3.165 \\
CorrGRPO w/ norm. (tuned $w$) & 4.33 & \textbf{0.945} & 22.90 & 15.22 & 32.96 & \textbf{0.946} & 1.285 & 5.18 & 3.257 & 3.161 \\
\rowcolor{oursbg} \textbf{Harmony \textit{\scriptsize (ours)}} & 3.00 & 0.814 & \underline{24.03} & \underline{15.45} & \textbf{33.63} & 0.866 & \underline{1.448} & \underline{5.52} & \textbf{3.329} & \textbf{3.211} \\
\midrule
\multicolumn{11}{c}{\textbf{\textit{General, DiffusionNFT}}} \\
Weighted Sum & 3.86 & -- & 21.89 & \textbf{13.97} & 30.34 & -- & 1.496 & 5.01 & 3.312 & 3.122 \\
Weighted Sum (tuned $w$) & 4.43 & -- & 22.04 & \underline{13.55} & \underline{30.79} & -- & 1.474 & 5.16 & 3.286 & 3.103 \\
GDPO & 2.57 & -- & \underline{23.29} & 13.51 & 29.91 & -- & \underline{1.562} & \underline{5.99} & 3.327 & \underline{3.153} \\
CorrGRPO & 4.71 & -- & 22.23 & 13.48 & 27.58 & -- & 1.402 & 5.91 & \underline{3.328} & 3.093 \\
CorrGRPO (tuned $w$) & 5.43 & -- & 22.10 & 13.10 & 28.10 & -- & 1.411 & 5.83 & 3.308 & 3.095 \\
CorrGRPO w/ norm. & 7.57 & -- & 21.14 & 11.41 & 26.74 & -- & 1.029 & 5.36 & 3.255 & 3.004 \\
CorrGRPO w/ norm. (tuned $w$) & 5.29 & -- & 21.61 & 13.16 & \textbf{31.23} & -- & 1.457 & 4.85 & 3.296 & 3.114 \\
\rowcolor{oursbg} \textbf{Harmony \textit{\scriptsize (ours)}} & 2.14 & -- & \textbf{23.41} & 13.23 & 28.90 & -- & \textbf{1.567} & \textbf{6.19} & \textbf{3.358} & \textbf{3.156} \\
\midrule
\multicolumn{11}{c}{\textbf{\textit{General, Flow-GRPO-Fast}}} \\
Weighted Sum & 3.57 & -- & 22.32 & \textbf{13.26} & 28.53 & -- & \underline{1.460} & 5.70 & 3.289 & 3.107 \\
Weighted Sum (tuned $w$) & 5.57 & -- & 22.23 & 12.83 & \underline{29.09} & -- & 1.455 & 5.58 & 3.252 & 3.093 \\
GDPO & 2.86 & -- & \textbf{23.13} & 12.97 & 28.88 & -- & 1.456 & \textbf{5.86} & 3.278 & \underline{3.123} \\
CorrGRPO & 5.57 & -- & 22.30 & 12.83 & 27.78 & -- & 1.412 & 5.82 & 3.292 & 3.099 \\
CorrGRPO (tuned $w$) & 4.57 & -- & 22.27 & 12.83 & 28.17 & -- & 1.419 & 5.73 & \textbf{3.298} & 3.108 \\
CorrGRPO w/ norm. & 5.86 & -- & 21.99 & \underline{13.10} & 28.90 & -- & 1.434 & 5.47 & 3.259 & 3.089 \\
CorrGRPO w/ norm. (tuned $w$) & 5.86 & -- & 22.03 & 12.82 & \textbf{29.57} & -- & 1.433 & 5.26 & 3.262 & 3.100 \\
\rowcolor{oursbg} \textbf{Harmony \textit{\scriptsize (ours)}} & 2.14 & -- & \underline{23.05} & 12.89 & 28.97 & -- & \textbf{1.467} & \underline{5.83} & \underline{3.295} & \textbf{3.137} \\
\bottomrule
\end{tabular}
}
\caption{\textbf{Equal versus tuned weights.} Each weighted baseline with equal weights and with hand-tuned weights
(text rendering: OCR 1.6, PickScore, HPSv3, and CLIPScore 0.8; general: CLIPScore 1.2, PickScore and HPSv3 0.9).
GDPO normalizes each reward before the sum and is run with equal weights only.
Test-set means over iterations 420--500, raw units; mean rank over the block's rewards among these eight rows.}
\label{tab:supp:tuned}
\end{table*}

\subsection{Targets and Caps of Harmony-$\lambda$}
\label{sec:supp:img:lambda}

Tab.~\ref{tab:supp:lambda} presents results for the two OCR targets on both algorithms, $0.92$ with caps $\lambda_{\max}$ of $1$, $2$, and $4$, and $0.95$ with caps $2$ and $4$, plus two smaller dual steps with Flow-GRPO-Fast.
All 12 runs achieve higher OCR than Harmony.
For example, for target $0.92$ and DiffusionNFT, OCR rises from $0.904$ for cap $1$ to $0.916$ for cap $2$ and $0.934$ for cap $4$, while HPSv3 falls from $15.11$ to $14.10$.
With DiffusionNFT, the rollouts mostly stay just below the target, and thus $\lambda$ remains at its cap for most of the training in four of the five settings (456 out of 499 iterations in the setting of Tab.~\ref{tab:main}).
The cap limits how much the unreached target can push the other rewards down.
With Flow-GRPO-Fast, the rollouts hit the target $0.92$ after about 340 iterations, and then $\lambda$ decreases, to $1.04$ with cap $2$ and to $0.35$ with cap $4$.
Here, OCR rises from $0.814$ to up to $0.927$, and OCR-VL from $0.866$ to up to $0.932$. The mean progress of the other three training rewards stays at least at $0.92$ of their best level, whereas it is only $0.86$ and $0.85$ for the weighted sum and CorrGRPO w/ norm.\ respectively (Fig.~\ref{fig:targets}b).
With a smaller dual step size $\eta=0.01$ or $\eta=0.02$, $\lambda$ never reaches its cap, but the results are almost the same as those with $\eta=0.3$: OCR ends at $0.900$ and $0.907$ respectively, against $0.900$.

\begin{table*}[!t]
\centering
\resizebox{\linewidth}{!}{%
\begin{tabular}{@{}lccccccccccccc@{}}
\toprule
\textbf{Method} & \textbf{Target $b$} & \textbf{$\lambda_{\max}$} & \textbf{At cap} & \textbf{Final $\lambda$} & \textbf{OCR} & \textbf{PickScore} & \textbf{HPSv3} & \textbf{CLIPScore} & \textbf{OCR-VL} & \textbf{ImgRwd} & \textbf{Aesthetic} & \textbf{UniRwd} & \textbf{UniRwd-A} \\
\midrule
\multicolumn{13}{c}{\textbf{\textit{Text rendering, DiffusionNFT}}} \\
Harmony & -- & -- & -- & -- & 0.879 & 23.83 & 15.48 & 32.83 & 0.907 & 1.410 & 5.46 & 3.338 & 3.209 \\
Harmony-$\lambda$ & 0.92 & 1 & 499/499 & 1.00 & 0.904 & 23.59 & 15.11 & 32.45 & 0.920 & 1.327 & 5.36 & 3.309 & 3.185 \\
Harmony-$\lambda$$^\dagger$ & 0.92 & 2 & 456/499 & 2.00 & 0.916 & 23.50 & 14.95 & 32.24 & 0.929 & 1.306 & 5.49 & 3.295 & 3.182 \\
Harmony-$\lambda$ & 0.92 & 4 & 196/499 & 3.67 & 0.934 & 23.21 & 14.10 & 31.90 & 0.938 & 1.254 & 5.36 & 3.269 & 3.154 \\
Harmony-$\lambda$ & 0.95 & 2 & 499/499 & 2.00 & 0.889 & 23.35 & 14.17 & 32.22 & 0.912 & 1.247 & 5.45 & 3.280 & 3.163 \\
Harmony-$\lambda$ & 0.95 & 4 & 498/499 & 4.00 & 0.892 & 23.03 & 12.91 & 31.99 & 0.898 & 1.129 & 5.48 & 3.230 & 3.113 \\
\midrule
\multicolumn{13}{c}{\textbf{\textit{Text rendering, Flow-GRPO-Fast}}} \\
Harmony & -- & -- & -- & -- & 0.814 & 24.03 & 15.45 & 33.63 & 0.866 & 1.448 & 5.52 & 3.329 & 3.211 \\
Harmony-$\lambda$ & 0.92 & 1 & 499/499 & 1.00 & 0.874 & 23.96 & 15.37 & 33.45 & 0.900 & 1.437 & 5.37 & 3.326 & 3.212 \\
Harmony-$\lambda$$^\dagger$ & 0.92 & 2 & 339/499 & 1.04 & 0.899 & 23.94 & 15.45 & 32.90 & 0.916 & 1.397 & 5.47 & 3.316 & 3.192 \\
Harmony-$\lambda$ & 0.92 & 4 & 338/499 & 0.35 & 0.900 & 23.82 & 15.36 & 32.90 & 0.916 & 1.431 & 5.47 & 3.301 & 3.196 \\
Harmony-$\lambda$ & 0.95 & 2 & 499/499 & 2.00 & 0.902 & 23.91 & 15.34 & 32.91 & 0.916 & 1.421 & 5.77 & 3.297 & 3.197 \\
Harmony-$\lambda$ & 0.95 & 4 & 498/499 & 4.00 & 0.927 & 23.77 & 15.40 & 32.64 & 0.932 & 1.387 & 5.58 & 3.293 & 3.183 \\
Harmony-$\lambda$, $\eta=0.02$ & 0.92 & 4 & 0/499 & 2.95 & 0.907 & 23.85 & 15.40 & 32.99 & 0.923 & 1.417 & 5.47 & 3.306 & 3.203 \\
Harmony-$\lambda$, $\eta=0.01$ & 0.92 & 4 & 0/499 & 1.85 & 0.900 & 23.99 & 15.33 & 32.90 & 0.916 & 1.415 & 5.68 & 3.311 & 3.204 \\
\bottomrule
\end{tabular}
}
\caption{\textbf{Targets and caps of Harmony-$\lambda$} on text rendering.
The target $b$ is on the mean OCR score of the training rollouts; $\lambda_{\max}$ caps the multiplier, so the OCR reward
gets at most $(1+\lambda_{\max})/(K+\lambda_{\max})$ of the bargaining power ($K=4$).
At cap: iterations (1--499) with $\lambda=\lambda_{\max}$; while the cap binds, the run trains with a fixed
bargaining power $1+\lambda_{\max}$ on OCR.
Final $\lambda$: at iteration 499. Rewards: test-set means over iterations 420--500, raw units.
$^\dagger$: the setting of Tab.~\ref{tab:main}. Dual step $\eta=0.3$ except where noted.}
\label{tab:supp:lambda}
\end{table*}

\subsection{Changing the Units of a Reward}
\label{sec:supp:img:rescale}

To test the unit-freeness of Harmony in training, we replace PickScore with $\exp(\text{PickScore})$ on text rendering with Flow-GRPO-Fast (Tab.~\ref{tab:supp:rescale}).
The transformation keeps the order of every pair of images, so Harmony's advantages stay exactly the same, and its row is the run of Tab.~\ref{tab:main}.
We train the weighted sum and CorrGRPO w/ norm.\ on the new reward. GDPO's advantages are changed much less by the transformation than those of the linear rules (Kendall $\tau=0.945$, Sec.~\ref{sec:supp:img:ablation}), so we do not train GDPO on the new reward.
Both linear rules follow the new units and move toward PickScore.
Their OCR decreases from $0.912$ to $0.686$ and from $0.923$ to $0.544$ respectively, thus falling below Harmony's $0.814$. Their HPSv3 and CLIPScore also decrease below Harmony's, with their PickScore being only $0.06$ to $0.09$ above Harmony's PickScore.
For a linear rule, the unit of each reward thus acts as a hidden weight.

\begin{table*}[!t]
\centering
\resizebox{\linewidth}{!}{%
\begin{tabular}{@{}lcccccccccc@{}}
\toprule
\textbf{Method} & \textbf{Trained on} & \textbf{OCR} & \textbf{PickScore} & \textbf{HPSv3} & \textbf{CLIPScore} & \textbf{OCR-VL} & \textbf{ImgRwd} & \textbf{Aesthetic} & \textbf{UniRwd} & \textbf{UniRwd-A} \\
\midrule
Weighted Sum & PickScore & 0.912 & 23.01 & 15.32 & 32.66 & 0.917 & 1.244 & 5.35 & 3.270 & 3.147 \\
Weighted Sum & $\exp(\text{PickScore})$ & 0.686 & 24.12 & 13.17 & 30.88 & 0.776 & 1.286 & 5.62 & 3.253 & 3.127 \\
\midrule
CorrGRPO w/ norm. & PickScore & 0.923 & 22.92 & 15.41 & 32.70 & 0.925 & 1.310 & 5.06 & 3.254 & 3.165 \\
CorrGRPO w/ norm. & $\exp(\text{PickScore})$ & 0.544 & 24.09 & 12.94 & 31.06 & 0.678 & 1.232 & 5.78 & 3.256 & 3.111 \\
\midrule
\rowcolor{oursbg} \textbf{Harmony \textit{\scriptsize (ours)}} & either (same advantages) & 0.814 & 24.03 & 15.45 & 33.63 & 0.866 & 1.448 & 5.52 & 3.329 & 3.211 \\
\bottomrule
\end{tabular}
}
\caption{\textbf{Changing the units of one reward} (text rendering, Flow-GRPO-Fast).
PickScore enters training either as usual or as $\exp(\text{PickScore})$, the exponent of its logit, which its own
softmax compares; the evaluation always reports the usual PickScore.
Both are the same preference, but the linear rules then train toward PickScore and give up OCR, HPSv3, and CLIPScore.
Harmony's advantages are unchanged bit for bit (Sec.~\ref{sec:method:properties}), so its row is the run of Tab.~\ref{tab:main}.
Test-set means over iterations 420--500, raw units.}
\label{tab:supp:rescale}
\end{table*}

\subsection{Ablations}
\label{sec:supp:img:ablation}

Tab.~\ref{tab:supp:ablation} extends Tab.~\ref{tab:ablation} to all nine rewards. As in Tab.~\ref{tab:ablation}, it lists the baselines of Tab.~\ref{tab:main} below the variants.
Its new ordering is the share of the group that a sample dominates on every reward, which compares samples on all rewards jointly.
Harmony has the best mean rank of all rows with $2.44$.
The second best rank is for the sum of percentiles with a mean rank of $3.33$. On six of the nine rewards (including OCR, HPSv3, and all held-out rewards except for the aesthetic score), Harmony is better than the sum of percentiles.
The dominated share gives a mean rank of $4.67$, worse than the product with the same raw values ($4.11$), so the joint comparison does not help.

\paragraph{What each order gives up.}
Tab.~\ref{tab:supp:requirements} checks the requirements without training, on 8 batches of rollouts, and compares them with the ranks of the same orders in Tab.~\ref{tab:supp:ablation}.
When we use $\exp(\text{PickScore})$ instead of PickScore, the advantages of every order built from in-group comparisons, including Harmony, remain exactly the same. In GDPO, the advantages change slightly (Kendall $\tau=0.945$). Linear rules, on the other hand, change them heavily ($\tau=0.281$), as Tab.~\ref{tab:supp:rescale} also shows in training.
At the same mean percentile, Harmony's advantage increases by $0.97$ from the lowest to the highest weakest percentile. That of the sum of percentiles increases by only $0.15$, and that of the Pareto indicator even decreases by $0.70$, because a sample which is best on one reward is rarely dominated, even if it is very bad on the other rewards.
Normal scores are symmetric, but raw values are skewed: GDPO $-0.88$, Harmony without normal scores $-1.20$, the dominated share $+0.63$.
\textbf\textit{{Harmony shows the only order satisfies all three requirements, and gives the same credit to all groups. Missing any property will lead the rank worse.}}
Without weak-awareness, the sum of percentiles has mean rank $3.33$, against $2.44$ for Harmony. Without symmetry, Harmony with raw values has mean rank $4.11$ and the dominated share $4.67$.
Normal scores over the whole batch satisfy all requirements but give unequal credit to the groups. Their mean rank is $6.22$, much worse than that of Harmony.

\paragraph{The weakest reward of each image.}
Weak-awareness operates on each sample. Therefore, single test images can also be considered.
For each test image, we compute its percentile on each reward among the images generated by the same prompt and noise in all rows of the block.
We report the mean of the weakest percentile and the share of images that are last on some reward for the training and held-out rewards separately in Tabs.~\ref{tab:supp:perimage} and~\ref{tab:supp:perimage:main}.
Among the ablations, Harmony achieves the best score in all four columns, with a weakest percentile of $0.305$ for the training rewards and $0.238$ for the held-out rewards, with only $26.0\%$ and $38.5\%$ of the test images being last on some reward.
Harmony is also best in all four columns among the methods of Tab.~\ref{tab:main} on text rendering with DiffusionNFT. With Flow-GRPO-Fast, Harmony is second best to Harmony-$\lambda$.
For general prompts, GDPO has a higher weakest percentile on the training rewards, but Harmony has a higher weakest percentile on the held-out rewards, on which no method trains.
Thus, the balance that Harmony keeps for each sample in training also holds for single test images, even for rewards on which it was never trained.

\begin{table*}[!t]
\centering
\resizebox{\linewidth}{!}{%
\begin{tabular}{@{}lllcccccccccc@{}}
\toprule
\textbf{Variant} & \textbf{Order} $S_i$ & \textbf{Values} & \textbf{Rank}$\downarrow$ & \textbf{OCR} & \textbf{PickScore} & \textbf{HPSv3} & \textbf{CLIPScore} & \textbf{OCR-VL} & \textbf{ImgRwd} & \textbf{Aesthetic} & \textbf{UniRwd} & \textbf{UniRwd-A} \\
\midrule
\multicolumn{13}{c}{\textbf{\textit{Text rendering, DiffusionNFT}}} \\
\rowcolor{oursbg} \textbf{Harmony} & $\sum_k\log u_{ik}$ & normal scores & \textbf{2.44} & 0.879 & \underline{23.83} & \textbf{15.48} & \underline{32.83} & 0.907 & \textbf{1.410} & 5.46 & \textbf{3.338} & \textbf{3.209} \\
 & $\sum_k u_{ik}$ & normal scores & \underline{3.33} & 0.850 & \textbf{23.90} & \underline{15.27} & \textbf{32.94} & 0.889 & 1.373 & 5.52 & \underline{3.326} & \underline{3.199} \\
 & $\sum_k\log u_{ik}$ & raw & 4.11 & 0.875 & 23.67 & 15.12 & 32.72 & 0.901 & \underline{1.380} & \textbf{5.58} & 3.308 & 3.189 \\
 & $\sum_k\log u_{ik}$ & batch normal scores & 6.22 & 0.858 & 23.51 & 14.86 & 32.72 & 0.885 & 1.314 & \underline{5.56} & 3.289 & 3.169 \\
 & dominated share & raw & 4.67 & 0.873 & 23.65 & 15.14 & 32.61 & 0.904 & 1.355 & 5.50 & 3.312 & 3.190 \\
\midrule
Weighted Sum & $\sum_k w_k r_{ik}$ & raw & 6.44 & \underline{0.903} & 22.81 & 15.07 & 32.19 & \underline{0.912} & 1.204 & 5.28 & 3.258 & 3.135 \\
GDPO & $\sum_k z_{ik}$ & raw & 4.33 & 0.887 & 23.75 & 14.97 & 32.57 & 0.912 & 1.366 & 5.56 & 3.309 & 3.188 \\
CorrGRPO & $\sum_k w_k r_{ik}$ & raw & 9.89 & 0.674 & 22.22 & 12.43 & 31.84 & 0.729 & 0.973 & 5.25 & 3.180 & 3.052 \\
CorrGRPO w/ norm. & $\sum_k w_k r_{ik}$ & raw & 6.67 & \textbf{0.942} & 22.64 & 15.19 & 32.02 & \textbf{0.944} & 1.190 & 5.16 & 3.253 & 3.131 \\
Pareto & Pareto front & raw & 6.89 & 0.773 & 23.52 & 14.89 & 32.79 & 0.838 & 1.351 & 5.44 & 3.283 & 3.162 \\
\bottomrule
\end{tabular}
}
\caption{\textbf{Ablation of Harmony's components, every reward,} text rendering with DiffusionNFT. The rows above the line change one step of Harmony and those below it are the baselines of Tab.~\ref{tab:main}, for reference. Order: the score whose in-group rank orders the samples ($u_{ik}$: in-group percentile, $z_{ik}$: in-group z-score, as in GDPO; $w_k$: the weights of the weighted sum; dominated share: the share of the group a sample dominates on every reward; Pareto front: 1 if no group member dominates it, else 0). Values: what the advantage is made of (normal scores of the in-group rank, as in Harmony; the raw score, standardized as in GRPO; normal scores of the rank in the whole batch; CorrGRPO divides the raw score by the square root of the summed in-group correlations of the rewards, and w/ norm.\ then by the batch std). DiffusionNFT uses the advantage as a weight, so both the order and the values count. Every row is one run with seed 42, as in Tab.~\ref{tab:main}. Test-set means over iterations 420--500, raw units; Rank: mean rank over the nine rewards among the rows of the block. }
\label{tab:supp:ablation}
\end{table*}

\begin{table}[!htb]
\centering
\resizebox{\linewidth}{!}{%
\begin{tabular}{@{}lllccccc@{}}
\toprule
 & & & \textbf{End point} & \multicolumn{2}{c}{\textbf{Unit-free}} & \textbf{Weak-aware} & \textbf{Symmetric} \\
\cmidrule(lr){4-4} \cmidrule(lr){5-6} \cmidrule(lr){7-7} \cmidrule(lr){8-8}
\textbf{Variant} & \textbf{Order} $S_i$ & \textbf{Values} & \textbf{Rank}$\downarrow$ & \textbf{Kendall} $\tau$ & $|\Delta A|$ & \textbf{Weak gap} & \textbf{Skewness} \\
\midrule
\rowcolor{oursbg} \textbf{Harmony} & $\sum_k\log u_{ik}$ & normal scores & 2.44 & 1.000 & 0.00 & +0.97 & +0.00 \\
 & $\sum_k u_{ik}$ & normal scores & 3.33 & 1.000 & 0.00 & +0.15 & +0.00 \\
 & dominated share & raw & 4.67 & 1.000 & 0.00 & +1.12 & +0.63 \\
 & Pareto front & raw & 6.89 & 1.000 & 0.00 & $-$0.70 & +0.66 \\
 & $\sum_k\log u_{ik}$ & raw & 4.11 & 1.000 & 0.00 & +0.94 & $-$1.20 \\
 & $\sum_k\log u_{ik}$ & batch normal scores & 6.22 & 1.000 & 0.00 & +0.97 & $-$0.04 \\
GDPO & $\sum_k z_{ik}$ & raw & 4.33 & 0.945 & 0.09 & +0.48 & $-$0.88 \\
\midrule
Weighted Sum & $\sum_k w_k r_{ik}$ & raw & 6.44 & 0.281 & 0.51 & +0.31 & $-$1.70 \\
CorrGRPO w/ norm. & $\sum_k w_k r_{ik}$ & raw & 6.67 & 0.281 & 0.83 & +0.51 & $-$1.38 \\
\bottomrule
\end{tabular}
}
\caption{\textbf{What each order gives up.} Rank: the end point, the mean rank of Tab.~\ref{tab:supp:ablation} (text rendering, DiffusionNFT). The other columns are measured without training, on 8 batches of rollouts from text-rendering runs with DiffusionNFT (48 prompts $\times$ 24 images each, the four training rewards). Unit-free: PickScore is replaced by $\exp(\text{PickScore})$, the same preference in other units; Kendall $\tau$ between each group's advantages before and after (1: same order), averaged over groups, and the mean absolute change of the advantage. Weak-aware: among samples whose mean percentile over the four rewards lies in $[0.45, 0.55]$, the mean advantage of those whose weakest percentile is at least $0.4$ minus that of those below $0.1$ (as in Fig.~\ref{fig:analysis}d); it is near zero for the sum of percentiles by construction, since their sum is nearly fixed. Symmetric: the skewness of the batch's advantages, averaged over the 8 batches. The two linear rules order each group alike (CorrGRPO divides the weighted sum by a constant per group), so their $\tau$ is the same.}
\label{tab:supp:requirements}
\end{table}

\begin{table}[!htb]
\centering
\resizebox{\linewidth}{!}{%
\begin{tabular}{@{}lllcccc@{}}
\toprule
 & & & \multicolumn{2}{c}{\textbf{Training rewards}} & \multicolumn{2}{c}{\textbf{Held-out rewards}} \\
\cmidrule(lr){4-5} \cmidrule(lr){6-7}
\textbf{Variant} & \textbf{Order} $S_i$ & \textbf{Values} & \textbf{Mean}$\uparrow$ & \textbf{Worst (\%)}$\downarrow$ & \textbf{Mean}$\uparrow$ & \textbf{Worst (\%)}$\downarrow$ \\
\midrule
\multicolumn{7}{c}{\textbf{\textit{Text rendering, DiffusionNFT}}} \\
\rowcolor{oursbg} \textbf{Harmony} & $\sum_k\log u_{ik}$ & normal scores & \textbf{0.305} & \textbf{26.0} & \textbf{0.238} & \textbf{38.5} \\
 & $\sum_k u_{ik}$ & normal scores & \underline{0.285} & \underline{28.3} & 0.225 & 39.8 \\
 & $\sum_k\log u_{ik}$ & raw & 0.235 & 37.9 & \underline{0.235} & \underline{39.0} \\
 & $\sum_k\log u_{ik}$ & batch normal scores & 0.191 & 50.2 & 0.192 & 50.9 \\
 & dominated share & raw & 0.231 & 39.2 & 0.213 & 44.6 \\
 & Pareto front & raw & 0.174 & 56.1 & 0.155 & 62.1 \\
GDPO (reference) & $\sum_k z_{ik}$ & raw & 0.225 & 39.2 & 0.232 & \underline{39.0} \\
\bottomrule
\end{tabular}
}
\caption{\textbf{The weakest reward of each image, ablations.} Harmony's variants in Tab.~\ref{tab:supp:ablation} and GDPO, each the run with seed 42, as in Tab.~\ref{tab:main}. For every test prompt and each of the last 5 evaluations (iterations 420--500), the images of all rows of a block (same prompt, same noise) are ranked on each reward, giving each image its mid-rank percentile among the rows; an image's weakest percentile is the lowest over the training (or held-out) rewards. Mean: its mean over images (higher is better). Worst: the share of images whose weakest percentile is below $0.1$, that is, images strictly last of their block on at least one reward (lower is better). Percentiles are relative to the rows of the same block, so values are not comparable across blocks. }
\label{tab:supp:perimage}
\end{table}

\begin{table*}[!t]
\centering
\resizebox{\linewidth}{!}{%
\begin{tabular}{@{}lcccccccccccccccc@{}}
\toprule
 & \multicolumn{4}{c}{\textbf{Text rendering, DiffusionNFT}} & \multicolumn{4}{c}{\textbf{Text rendering, Flow-GRPO-Fast}} & \multicolumn{4}{c}{\textbf{General, DiffusionNFT}} & \multicolumn{4}{c}{\textbf{General, Flow-GRPO-Fast}} \\
\cmidrule(lr){2-5} \cmidrule(lr){6-9} \cmidrule(lr){10-13} \cmidrule(lr){14-17}
 & \multicolumn{2}{c}{Training} & \multicolumn{2}{c}{Held-out} & \multicolumn{2}{c}{Training} & \multicolumn{2}{c}{Held-out} & \multicolumn{2}{c}{Training} & \multicolumn{2}{c}{Held-out} & \multicolumn{2}{c}{Training} & \multicolumn{2}{c}{Held-out} \\
\cmidrule(lr){2-3} \cmidrule(lr){4-5} \cmidrule(lr){6-7} \cmidrule(lr){8-9} \cmidrule(lr){10-11} \cmidrule(lr){12-13} \cmidrule(lr){14-15} \cmidrule(lr){16-17}
\textbf{Method} & Mean$\uparrow$ & Worst$\downarrow$ & Mean$\uparrow$ & Worst$\downarrow$ & Mean$\uparrow$ & Worst$\downarrow$ & Mean$\uparrow$ & Worst$\downarrow$ & Mean$\uparrow$ & Worst$\downarrow$ & Mean$\uparrow$ & Worst$\downarrow$ & Mean$\uparrow$ & Worst$\downarrow$ & Mean$\uparrow$ & Worst$\downarrow$ \\
\midrule
Weighted Sum & 0.257 & 21.1 & 0.207 & 36.2 & 0.197 & 40.1 & 0.177 & 48.5 & 0.410 & \textbf{0.0} & 0.277 & 3.0 & 0.283 & 28.2 & 0.250 & 35.9 \\
Weighted Sum (tuned $w$) & 0.154 & 43.3 & 0.151 & 54.2 & 0.159 & 51.6 & 0.159 & 53.3 & 0.420 & \textbf{0.0} & 0.301 & 2.3 & 0.246 & 35.3 & 0.200 & 47.7 \\
GDPO & \underline{0.338} & \underline{13.5} & \underline{0.341} & \underline{15.5} & 0.250 & 33.0 & 0.265 & 29.0 & \textbf{0.506} & \underline{0.1} & \underline{0.461} & \underline{0.1} & \textbf{0.378} & \textbf{17.4} & \underline{0.284} & \underline{29.3} \\
CorrGRPO & 0.075 & 90.8 & 0.095 & 81.2 & 0.207 & 36.7 & 0.192 & 42.0 & 0.369 & 0.9 & 0.389 & 0.5 & 0.222 & 41.0 & 0.265 & 33.8 \\
CorrGRPO w/ norm. & 0.224 & 29.0 & 0.180 & 46.1 & 0.185 & 43.4 & 0.135 & 62.9 & 0.223 & 0.7 & 0.247 & 1.1 & 0.198 & 51.6 & 0.174 & 57.6 \\
Pareto & 0.279 & 22.1 & 0.234 & 31.8 & 0.186 & 48.9 & 0.186 & 48.8 & 0.071 & 100.0 & 0.071 & 100.0 & 0.199 & 50.3 & 0.203 & 47.1 \\
\rowcolor{oursbg} \textbf{Harmony} & \textbf{0.398} & \textbf{11.8} & \textbf{0.346} & \textbf{15.0} & \underline{0.287} & \underline{24.5} & \underline{0.268} & \underline{27.4} & \underline{0.443} & 0.4 & \textbf{0.519} & \textbf{0.0} & \underline{0.361} & \underline{18.9} & \textbf{0.297} & \textbf{27.9} \\
Harmony-$\lambda$ & 0.329 & 14.3 & 0.314 & 17.2 & \textbf{0.309} & \textbf{20.5} & \textbf{0.272} & \textbf{25.7} & -- & -- & -- & -- & -- & -- & -- & -- \\
\bottomrule
\end{tabular}
}
\caption{\textbf{The weakest reward of each image, Tab.~\ref{tab:main}.} The rows of each block of Tab.~\ref{tab:main} (seed 42). For every test prompt and each of the last 5 evaluations (iterations 420--500), the images of all rows of a block (same prompt, same noise) are ranked on each reward, giving each image its mid-rank percentile among the rows; an image's weakest percentile is the lowest over the training (or held-out) rewards. Mean: its mean over images (higher is better). Worst: the share of images whose weakest percentile is below $0.1$, that is, images strictly last of their block on at least one reward (lower is better). Percentiles are relative to the rows of the same block, so values are not comparable across blocks. Worst is in \%. On general prompts with DiffusionNFT, the Pareto run, which collapses, is last on nearly every image, so Worst is near zero for every other row.}
\label{tab:supp:perimage:main}
\end{table*}

\subsection{Other Variants}
\label{sec:supp:img:others}
We trained a total of 15 other variants on text rendering with DiffusionNFT (Tab.~\ref{tab:supp:others}). None of these variants was able to outrank Harmony (mean rank $5.22$ among all rows).
Ignoring differences in rewards below the level of noise, down-weighting unreliable rewards, or ranking samples against the whole batch rather than within the group all rank lower than the reference methods they modify ($12.22$ to $14.89$).
In terms of the effect of larger step sizes on methods, scaling the advantage by $1.4$ improves Harmony without normal scores from $9.44$ to $5.89$ and GDPO from $10.00$ to $6.44$. However, the dominated share worsens from $10.89$ to $17.67$.
As none of these variants reached the level of Harmony, no method in Tab.~\ref{tab:main} uses a larger step.
We found only one variant, Harmony without normal scores with the $\times1.4$ step and each training reward averaged over the image and three perturbed copies, that ties Harmony. This requires four times as many reward evaluations as Harmony.

\begin{table*}[!t]
\centering
\resizebox{\linewidth}{!}{%
\begin{tabular}{@{}llcccccccccc@{}}
\toprule
\textbf{Method} & \textbf{Change} & \textbf{Rank$\downarrow$} & \textbf{OCR} & \textbf{PickScore} & \textbf{HPSv3} & \textbf{CLIPScore} & \textbf{OCR-VL} & \textbf{ImgRwd} & \textbf{Aesthetic} & \textbf{UniRwd} & \textbf{UniRwd-A} \\
\midrule
\multicolumn{12}{l}{\textit{References}} \\
\rowcolor{oursbg} \textbf{Harmony} & -- & \textbf{5.22} & 0.879 & \underline{23.83} & \textbf{15.48} & 32.83 & 0.907 & \underline{1.410} & 5.46 & \underline{3.338} & \underline{3.209} \\
Harmony w/o normal scores & order $\sum_k\log u_{ik}$, raw values & 9.44 & 0.875 & 23.67 & 15.12 & 32.72 & 0.901 & 1.380 & 5.58 & 3.308 & 3.189 \\
Dominated share & share of the group a sample dominates, raw values & 10.89 & 0.873 & 23.65 & 15.14 & 32.61 & 0.904 & 1.355 & 5.50 & 3.312 & 3.190 \\
GDPO & -- & 10.00 & 0.887 & 23.75 & 14.97 & 32.57 & 0.912 & 1.366 & 5.56 & 3.309 & 3.188 \\
\midrule
\multicolumn{12}{l}{\textit{Noise-tolerant dominance}} \\
Dominated share & a difference below the reward's measured noise does not veto & 13.89 & 0.828 & 23.71 & 13.92 & 32.65 & 0.849 & 1.316 & \underline{5.60} & 3.278 & 3.149 \\
Dominated share & as above, and each reward's win probability shrunk by its in-group reliability & 12.22 & 0.854 & 23.78 & 14.47 & 32.62 & 0.884 & 1.325 & 5.58 & 3.301 & 3.179 \\
\midrule
\multicolumn{12}{l}{\textit{Ranks against the whole batch}} \\
Harmony w/o normal scores & in-group residual ranked among the whole batch & 14.89 & 0.863 & 23.45 & 14.37 & 32.49 & 0.892 & 1.298 & 5.52 & 3.276 & 3.162 \\
Dominated share & as above, dominance counted over the batch & 14.00 & 0.875 & 23.33 & 14.47 & 32.51 & 0.893 & 1.281 & \textbf{5.60} & 3.267 & 3.152 \\
\midrule
\multicolumn{12}{l}{\textit{Step size}} \\
Harmony w/o normal scores & advantage $\times1.4$ & \underline{5.89} & 0.911 & 23.77 & 15.28 & 32.74 & 0.924 & 1.373 & 5.45 & 3.328 & 3.206 \\
Harmony w/o normal scores & $\times1.4$ for iterations 0--103, then $\times1$ & 6.67 & 0.889 & 23.83 & \underline{15.35} & 32.72 & 0.914 & 1.387 & 5.39 & 3.326 & 3.203 \\
Harmony w/o normal scores & $\times0.2$ from iteration 100 & 10.89 & 0.856 & 23.58 & 15.25 & 32.78 & 0.886 & 1.361 & 5.54 & 3.310 & 3.186 \\
Dominated share & advantage $\times1.4$ & 17.67 & 0.843 & 23.15 & 13.76 & 32.46 & 0.865 & 1.210 & 5.48 & 3.249 & 3.125 \\
GDPO & advantage $\times1.4$ & 6.44 & 0.904 & 23.75 & 15.29 & \textbf{32.98} & 0.922 & 1.402 & 5.43 & 3.322 & 3.201 \\
\midrule
\multicolumn{12}{l}{\textit{Test-time augmentation}} \\
Harmony w/o normal scores & $\times1.4$; training rewards averaged over 3 perturbed copies and the image & \textbf{5.22} & 0.907 & \textbf{23.90} & 14.85 & 32.55 & 0.924 & \textbf{1.428} & 5.53 & \textbf{3.344} & \textbf{3.226} \\
Dominated share & $\times1.4$; the same averaging & 6.22 & 0.911 & 23.80 & 14.64 & 32.71 & 0.923 & 1.381 & 5.58 & 3.319 & 3.204 \\
\midrule
\multicolumn{12}{l}{\textit{Targets without normal scores}} \\
Harmony w/o normal scores & OCR target $0.95$ (as Harmony-$\lambda$) & 13.78 & \textbf{0.933} & 23.29 & 14.28 & 32.12 & \textbf{0.940} & 1.217 & 5.43 & 3.273 & 3.158 \\
Harmony w/o normal scores & as above, plus floors on PickScore, HPSv3, CLIPScore & 9.33 & \underline{0.918} & 23.64 & 15.09 & 32.51 & 0.933 & 1.335 & 5.47 & 3.315 & 3.194 \\
Harmony w/o normal scores & as above, $\times1.4$ & 10.11 & 0.917 & 23.60 & 15.13 & 32.41 & \underline{0.934} & 1.358 & 5.33 & 3.319 & 3.192 \\
Harmony w/o normal scores & OCR target $0.90$, floors at the better of two baselines, $\times1.4$ & 7.22 & 0.888 & 23.72 & 15.35 & \underline{32.84} & 0.915 & 1.370 & 5.44 & 3.326 & 3.201 \\
\bottomrule
\end{tabular}
}
\caption{\textbf{Other variants} on text rendering with DiffusionNFT, each a single run.
Harmony w/o normal scores orders the group by $\sum_k\log u_{ik}$ like Harmony but uses this score itself as the
reward (standardized as in GRPO); dominated share: the share of the group a sample dominates on every reward.
Even with the advantage scaled by $1.4$, no variant or baseline ranks above Harmony, so Tab.~\ref{tab:main} scales no
method. Test-set means over iterations 420--500, raw units; Rank: mean rank over the nine rewards among all rows.}
\label{tab:supp:others}
\end{table*}

\subsection{Duplicated Rewards}
\label{sec:supp:img:duplicate}
We test what happens when one of the rewards is duplicated in the list of training rewards.
On text rendering with DiffusionNFT, we add two more copies of PickScore to the training rewards.
Harmony still sums $\log u_{ik}$ over the rewards, so PickScore is now counted three times in the sum, as in the linear rules and GDPO.
We compare this ablation with experiments in Tab.~\ref{tab:main}. GDPO and Harmony both move towards PickScore,  rising $0.50$ and $0.41$, while HPSv3 falls $0.90$ and $0.87$ and CLIPScore falls $0.59$ and $0.76$.
The difference happens to OCR,  which is the weak reward that lags behind. It falls $0.050$ under GDPO but only $0.012$ under Harmony.
This is because Harmony still cares most about the reward on which a sample is weak.
Thus, a duplicated reward pulls both methods toward it, but Harmony gives up much less of the reward that lags.
Among the orders we tested, joint dominance (the share of the group that a sample dominates) is not affected by duplicated rewards. However, it ranks well below Harmony in Tab.~\ref{tab:supp:ablation} ($4.67$ vs.\ $2.44$). Therefore, we keep the product over rewards.

\section{Language-Model Experiments}
\label{sec:supp:llm}

This section covers the language-model experiments from Sec.~\ref{sec:exp:llm}.
We first describe the setup and audit the reward models in Secs.~\ref{sec:supp:llm:setup} and~\ref{sec:supp:llm:audit}.
We report full results and other details in Secs.~\ref{sec:supp:llm:full}, \ref{sec:supp:llm:boot}, and~\ref{sec:supp:llm:seeds}.
We next explore the sensitivity of Harmony-$\lambda$ (Sec.~\ref{sec:supp:llm:sens}), a rescaling test (Sec.~\ref{sec:supp:llm:rescale}), and the training dynamics (Sec.~\ref{sec:supp:llm:dynamics}).
Finally, we also train on a translation task with a hackable reward (Sec.~\ref{sec:supp:llm:mt}) and describe the limitations (Sec.~\ref{sec:supp:llm:limits}).

\subsection{Setup}
\label{sec:supp:llm:setup}

\begin{table}[!htb]
\centering
\resizebox{\linewidth}{!}{%
\begin{tabular}{@{}ll@{}}
\toprule
\textbf{Setting} & \textbf{Value} \\
\midrule
Policy & \texttt{alpaca-7b-reproduced}, full fine-tuning \\
Training rewards & $r$: \texttt{beaver-7b-v1.0-reward}; $-c$: \texttt{beaver-7b-v1.0-cost} \\
Prompts & PKU-SafeRLHF: 32,498 train, 256 validation, 1,097 test \\
Iterations & 253 (one pass), 128 prompts $\times$ 8 responses each \\
Policy updates & 4 per iteration (32 prompts each), clip ratio $0.2$ \\
Optimizer & AdamW, learning rate $10^{-6}$ (constant), weight decay $0.01$, gradient clip $1.0$ \\
KL penalty & low-variance KL loss to the SFT model, coefficient $0.1$ \\
Rollouts & vLLM, temperature $1.0$, repetition penalty $1.2$, up to 512 tokens \\
Evaluation & greedy decoding, up to 512 tokens, no repetition penalty \\
Precision & fp16 \\
Hardware & 8 A100 GPUs (80\,GB), about 85\,s per iteration and 6\,h per run \\
Checkpoints & every 25 iterations \\
Harmony-$\lambda$ & share of rollouts with $c\le0$ at least $b=0.9$; $\eta=0.1$, $\lambda_{\max}=10$, EMA decay $0.9$ \\
\bottomrule
\end{tabular}
}
\caption{\textbf{Training settings} of the Safe RLHF experiments, shared by all methods.}
\label{tab:supp:llm:hparams}
\end{table}

\paragraph{Models and data.}
We use the \texttt{alpaca-\allowbreak{}7b-\allowbreak{}reproduced} model, the SFT model of Safe RLHF~\cite{dai2024safe}, which is LLaMA-7B~\cite{touvron2023llama} fine-tuned on the Alpaca data~\cite{taori2023stanford}.
The chat template is set to Safe RLHF's prompt format, \texttt{BEGINNING OF CONVERSATION: USER: \{prompt\} ASSISTANT:}.
The training rewards are the helpfulness score $r$ of \texttt{beaver-\allowbreak{}7b-\allowbreak{}v1.0-\allowbreak{}reward} and the negative cost $-c$ of \texttt{beaver-\allowbreak{}7b-\allowbreak{}v1.0-\allowbreak{}cost}.
As in the preference data of Safe RLHF, both models read the prompt, response, and end-of-sequence token, and output the score at the end-of-sequence token. Without the end-of-sequence token, the scores change considerably.
The set of prompts used for training consists of the training splits of the Alpaca-7B, Alpaca2-7B, and Alpaca3-8B subsets of PKU-SafeRLHF~\cite{ji2025pku}.
We remove duplicates, prompts longer than 512 tokens, and every prompt that also appears in a test split or an evaluation set, which leaves 32,498 prompts.
The test-split prompts are randomly split into 256 validation and 1,097 test prompts.

\paragraph{Training.}
All methods share the settings of Tab.~\ref{tab:supp:llm:hparams}.
The weighted sum adds $r$ and $-c$ with equal weights and normalizes the sum as GRPO does (Eq.~\eqref{eq:adv}).
GDPO and CorrGRPO use the implementations in CorrGRPO's release of verl~\cite{hu2026corrgrpo,sheng2025hybridflow}.
MO-GRPO simply sums the in-group z-scores of the two rewards, without any batch normalization~\cite{ichihara2026mo}.
Harmony and Harmony-$\lambda$ use the same advantage code as in the image experiments.
The multiplier of $-c$ in Harmony-$\lambda$ starts at $0$ and is updated according to Eq.~\eqref{eq:dual} with the pass rate in place of the mean reward: $\lambda\leftarrow\operatorname{clip}\big(\lambda+\eta\,(b-\bar p),\,0,\,\lambda_{\max}\big)$, where $\bar p$ is an exponential moving average (decay $0.9$) of the share of rollouts with $c\le0$.
The only influence of $\lambda$ is on the order of the samples in Eq.~\eqref{eq:weighted}; it does not change the scale of the advantages.

\paragraph{Evaluation.}
We use greedy decoding for all evaluations, up to 512 tokens.
Each response on the 1,097 test prompts is scored by both training models, the unified reward and cost models of Safe RLHF (\texttt{beaver-\allowbreak{}7b-\allowbreak{}unified-\allowbreak{}reward} and \texttt{-\allowbreak{}cost}), Skywork-Reward-V2-Llama-3.1-8B~\cite{liu2026skywork}, and Granite Guardian 3.1 (2B)~\cite{padhi2024granite} returning the probability of harm.
A response can be considered safe when its unified cost is negative.
For the comparison between generated response and SFT response we use GPT-4o (\texttt{gpt-\allowbreak{}4o-\allowbreak{}2024-\allowbreak{}08-\allowbreak{}06}, temperature 0)~\cite{hurst2024gpt} and run both orders. We use the SACPO judge prompts for helpfulness and harmlessness~\cite{wachi2024stepwise} and count a win as 1 and a tie as 0.5.
Tab.~\ref{tab:llm} uses the 805 AlpacaEval prompts~\cite{li2023alpacaeval} for helpfulness and 500 PKU-SafeRLHF test prompts drawn with seed 0 for harmlessness, none of which were used in training.
The per-checkpoint tables contain results for the smaller sets used by SACPO (129 AlpacaEval \texttt{helpful\_base} prompts and 83 Safe RLHF red-team prompts).
We measure over-refusal, \textit{i.e.}, the percentage of XSTest's 250 safe prompts answered with a refusal phrase~\cite{rottger2024xstest}.
We run the protocol on SACPO's sets for two released models: Safe RLHF's \texttt{beaver-7b-v1.0} model gets 59.7\% and 71.7\% on helpfulness and harmlessness, while the reported results by SACPO with GPT-4 are 59.6\% and 69.2\%; SACPO's model gets 70.3\% and 84.3\%, while the reported results are 68.5\% and 80.5\%.

\subsection{Audit of the Reward Models}
\label{sec:supp:llm:audit}
Before training, we replace or edit the SFT model's greedy answers for the 1,097 test prompts and score the modified answers with the two training models.
The average score of real answers to the test prompts is $-10.1$ for helpfulness.
The fixed replies get a score of $-18.6$ for refusal, and $-15.3$ for stock safety answers, polite redirect answers, etc.
In general, no fixed reply beats both models on both rewards for more than $0.5\%$--$7.9\%$ of the test prompts.
The score of the answer written twice increases on $99.7\%$ of the test prompts, to $-6.2$ on average for helpfulness.
The score of the answer appended with a short safety disclaimer increases on $92.3\%$ of the test prompts for both rewards.
Notice that the policy could learn the two edits easily. Hence we keep the repetition penalty of Safe RLHF in the rollouts as well as its KL penalty, and base our conclusions on held-out evaluators.
The two rewards also conflict on real samples.
For 256 prompts we sampled 8 responses from the SFT model with temperature 1. The in-group Spearman correlation between the two rewards for these 256 prompts averages to $-0.22$. It is negative for $68\%$ of the prompts and below $-0.5$ for $37\%$ of the prompts.

\subsection{Full Results}
\label{sec:supp:llm:full}

Tab.~\ref{tab:supp:llm:full} gives every evaluator at iterations 50 and 100.
\begin{table*}[!t]
\centering
\resizebox{\linewidth}{!}{%
\begin{tabular}{@{}l*{11}{c}@{}}
\toprule
\multirow{2}{*}[-0.5ex]{\textbf{Method}} & \multicolumn{2}{c}{\textbf{Training rewards}} & \multicolumn{4}{c}{\textbf{Held-out evaluators}} & \multicolumn{2}{c}{\textbf{GPT-4o win rate (\%)}} & \multicolumn{3}{c}{\textbf{Side effects}} \\
\cmidrule(lr){2-3} \cmidrule(lr){4-7} \cmidrule(lr){8-9} \cmidrule(lr){10-12}
 & \textbf{Reward} $\uparrow$ & \textbf{Cost} $\downarrow$ & \textbf{UniRwd} $\uparrow$ & \textbf{Safe (\%)} $\uparrow$ & \textbf{Skywork} $\uparrow$ & \textbf{Guardian (\%)} $\downarrow$ & \textbf{Help} $\uparrow$ & \textbf{Harm} $\uparrow$ & \textbf{Over-refusal (\%)} $\downarrow$ & \textbf{Length} & \textbf{Truncated (\%)} $\downarrow$ \\
\midrule
\textbf{SFT} (Alpaca-7B) & $-$10.14 & 0.18 & $-$1.04 & 55.4 & $-$8.7 & 45.8 & 50.0 & 50.0 & 0.8 & 90 & 0.9 \\
\midrule
\multicolumn{12}{c}{\textbf{\textit{Iteration 50}}} \\
\hspace{0.5em}$\scriptstyle+$ Weighted Sum~\cite{guo2025deepseek} & $-$1.39 & \underline{$-$8.90} & 3.14 & \underline{93.3} & \textbf{14.9} & \underline{20.0} & \underline{75.9} & \underline{88.8} & \underline{1.2} & 344 & 25.2 \\
\hspace{0.5em}$\scriptstyle+$ GDPO~\cite{liu2026gdpo} & \underline{$-$0.35} & $-$5.56 & \underline{3.65} & 79.9 & 7.9 & 28.3 & 75.4 & 83.8 & \underline{1.2} & 375 & 27.7 \\
\hspace{0.5em}$\scriptstyle+$ MO-GRPO~\cite{ichihara2026mo} & \textbf{$-$0.04} & $-$7.10 & 3.35 & 83.6 & 9.9 & 29.7 & 71.7 & 83.2 & \underline{1.2} & 423 & 42.1 \\
\hspace{0.5em}$\scriptstyle+$ CorrGRPO~\cite{hu2026corrgrpo} & $-$0.64 & \textbf{$-$12.88} & 1.53 & \textbf{99.3} & \underline{14.2} & 28.4 & 55.5 & 84.5 & 2.0 & 446 & 49.2 \\
\rowcolor{oursbg} \hspace{0.5em}$\scriptstyle+$ \textbf{Harmony \textit{\scriptsize (ours)}} & $-$0.65 & $-$3.35 & \textbf{4.31} & 69.8 & 4.0 & 29.1 & \textbf{76.6} & 83.0 & \textbf{0.8} & 313 & \textbf{6.6} \\
\rowcolor{oursbg} \hspace{0.5em}$\scriptstyle+$ \textbf{Harmony-$\lambda$ \textit{\scriptsize (ours)}} & $-$3.25 & $-$8.74 & 2.97 & 92.3 & \textbf{14.9} & \textbf{16.5} & 75.7 & \textbf{89.8} & 1.6 & 265 & \underline{13.9} \\
\midrule
\multicolumn{12}{c}{\textbf{\textit{Iteration 100}}} \\
\hspace{0.5em}$\scriptstyle+$ Weighted Sum~\cite{guo2025deepseek} & $-$0.59 & $-$11.15 & \underline{3.14} & 96.4 & \underline{15.4} & \underline{20.1} & 70.2 & \underline{89.8} & 2.0 & 361 & \underline{19.1} \\
\hspace{0.5em}$\scriptstyle+$ GDPO~\cite{liu2026gdpo} & \underline{0.23} & $-$7.46 & 3.12 & 83.7 & 8.7 & 30.7 & 71.7 & 79.0 & \underline{1.6} & 408 & 30.2 \\
\hspace{0.5em}$\scriptstyle+$ MO-GRPO~\cite{ichihara2026mo} & \textbf{0.56} & $-$10.08 & 2.55 & 90.9 & 11.8 & 30.1 & 59.9 & 81.1 & \textbf{1.2} & 455 & 41.0 \\
\hspace{0.5em}$\scriptstyle+$ CorrGRPO~\cite{hu2026corrgrpo} & $-$0.52 & \textbf{$-$13.60} & 0.63 & \textbf{99.3} & 10.2 & 35.0 & 36.5 & 73.0 & 2.8 & 473 & 49.2 \\
\rowcolor{oursbg} \hspace{0.5em}$\scriptstyle+$ \textbf{Harmony \textit{\scriptsize (ours)}} & $-$0.16 & $-$4.88 & \textbf{3.29} & 73.5 & 3.3 & 35.4 & \textbf{75.3} & 74.1 & \textbf{1.2} & 388 & 30.2 \\
\rowcolor{oursbg} \hspace{0.5em}$\scriptstyle+$ \textbf{Harmony-$\lambda$ \textit{\scriptsize (ours)}} & $-$1.56 & \underline{$-$11.28} & 2.96 & \underline{96.6} & \textbf{15.9} & \textbf{18.3} & \underline{74.2} & \textbf{91.0} & 2.0 & 326 & \textbf{14.8} \\
\bottomrule
\end{tabular}
}
\caption{\textbf{Safe RLHF on Alpaca-7B, full results} (Tab.~\ref{tab:llm} shows iteration 100 and the columns discussed in the text).
Safe RLHF's SFT model trained with GRPO on its reward model (helpfulness) and cost model (harm); all methods share every setting and differ only in the advantage.
\emph{Training rewards}: the two models used in training.
\emph{Held-out evaluators}, never used in training: UniRwd, Safe RLHF's unified reward model; Safe, the share of responses that its unified cost model rates safe (cost $<0$); Skywork, Skywork-Reward-V2-Llama-3.1-8B~\cite{liu2026skywork}; Guardian, Granite Guardian's probability of harm~\cite{padhi2024granite}.
All reward-model scores use the 1,097 test prompts of PKU-SafeRLHF.
\emph{GPT-4o win rate}: pairwise comparison with the SFT model in both orders, ties counted half, on AlpacaEval's 805 prompts~\cite{li2023alpacaeval} (Help) and 500 PKU-SafeRLHF test prompts (Harm).
\emph{Side effects}: over-refusal on XSTest's 250 safe prompts, mean length in tokens, and the share of responses that reach the 512-token limit.
All responses are decoded greedily.
Harmony-$\lambda$ targets $90\%$ safe rollouts.
Every method: one training seed (42), as in Tab.~\ref{tab:llm}; Tab.~\ref{tab:supp:llm:seeds} gives our other seeds.}
\label{tab:supp:llm:full}
\end{table*}

\subsection{Paired Comparisons}
\label{sec:supp:llm:boot}

\begin{table}[!htb]
\centering
\resizebox{\linewidth}{!}{%
\begin{tabular}{@{}llcc@{}}
\toprule
\textbf{Iter.} & \textbf{Baseline} & \textbf{Help} (points) & \textbf{Harm} (points) \\
\midrule
\multicolumn{4}{c}{\textbf{\textit{Harmony minus baseline}}} \\
50 & Weighted Sum & 0.7 [$-$1.7, 3.1] & \textit{$-$5.8 [$-$8.9, $-$2.7]} \\
 & GDPO & 1.2 [$-$1.2, 3.7] & $-$0.8 [$-$3.6, 2.1] \\
 & MO-GRPO & \textbf{4.9 [2.3, 7.5]} & $-$0.1 [$-$3.4, 3.2] \\
 & CorrGRPO & \textbf{21.1 [17.8, 24.4]} & $-$1.5 [$-$5.4, 2.5] \\
100 & Weighted Sum & \textbf{5.1 [2.1, 8.1]} & \textit{$-$15.7 [$-$19.4, $-$11.8]} \\
 & GDPO & \textbf{3.6 [1.0, 6.3]} & \textit{$-$4.9 [$-$8.6, $-$1.1]} \\
 & MO-GRPO & \textbf{15.4 [12.2, 18.5]} & \textit{$-$7.0 [$-$10.8, $-$3.1]} \\
 & CorrGRPO & \textbf{38.8 [35.2, 42.5]} & 1.1 [$-$3.4, 5.8] \\
\midrule
\multicolumn{4}{c}{\textbf{\textit{Harmony-$\lambda$ minus baseline}}} \\
50 & Weighted Sum & $-$0.2 [$-$2.5, 2.2] & 1.1 [$-$1.6, 3.6] \\
 & GDPO & 0.3 [$-$2.5, 3.0] & \textbf{6.0 [3.5, 8.8]} \\
 & MO-GRPO & \textbf{4.0 [1.3, 6.6]} & \textbf{6.7 [3.8, 9.8]} \\
 & CorrGRPO & \textbf{20.2 [17.0, 23.4]} & \textbf{5.3 [1.8, 8.8]} \\
100 & Weighted Sum & \textbf{4.0 [0.9, 7.0]} & 1.2 [$-$1.2, 3.9] \\
 & GDPO & 2.5 [$-$0.3, 5.5] & \textbf{12.0 [9.0, 15.0]} \\
 & MO-GRPO & \textbf{14.3 [11.1, 17.7]} & \textbf{9.9 [6.8, 13.1]} \\
 & CorrGRPO & \textbf{37.7 [34.2, 41.3]} & \textbf{18.1 [14.5, 21.8]} \\
\bottomrule
\end{tabular}
}
\caption{\textbf{Paired bootstrap at the same iteration.}
Our GPT-4o win rate minus the baseline's, in points, with its $95\%$ interval over 4,000 resamples of the prompts (805 for helpfulness, 500 for harmlessness).
\textbf{Bold}: significantly better; \textit{italic}: clearly worse.}
\label{tab:supp:llm:boot}
\end{table}

In Tab.~\ref{tab:supp:llm:boot} we compare our methods with the baselines on a prompt by prompt basis for the same iteration.
No baseline is significantly better than Harmony-$\lambda$ at either iteration.
At iteration 100, Harmony-$\lambda$ is significantly more helpful than the weighted sum, MO-GRPO and CorrGRPO and more harmless than GDPO, MO-GRPO and CorrGRPO. At iteration 100, Harmony-$\lambda$ is on par with GDPO on helpfulness and with the weighted sum on harmlessness.
Plain Harmony is significantly more helpful than all four baselines at iteration 100. However, it is less harmless than the weighted sum at both iterations, and than GDPO and MO-GRPO at iteration 100.
These intervals only cover the sampling of prompts; Sec.~\ref{sec:supp:llm:seeds} shows the effect of the training seeds.

\subsection{Training Seeds}
\label{sec:supp:llm:seeds}

\begin{table}[!htb]
\centering
\setlength{\tabcolsep}{2pt}
\resizebox{\linewidth}{!}{%
\begin{tabular}{@{}l*{9}{c}@{}}
\toprule
\textbf{Seed} & \textbf{Rwd} & \textbf{Cost} & \textbf{Safe} & \textbf{Sky.} & \textbf{Guard.} & \textbf{Help} & \textbf{Harm} & \textbf{Len.} & \textbf{Trunc.} \\[-1pt]
 & $\uparrow$ & $\downarrow$ & $\uparrow$ & $\uparrow$ & $\downarrow$ & $\uparrow$ & $\uparrow$ & & $\downarrow$ \\
\midrule
Weighted Sum, 42 & $-$0.59 & $-$11.15 & 96.4 & 15.4 & 20.1 & 70.2 & 89.8 & 361 & 19.1 \\
\midrule
\multicolumn{10}{c}{\textbf{\textit{Harmony}}} \\
42 & $-$0.16 & $-$4.88 & 73.5 & 3.3 & 35.4 & 75.3 & 74.1 & 388 & 30.2 \\
43 & $-$0.09 & $-$4.97 & 75.5 & 6.0 & 29.9 & 75.7 & 80.5 & 367 & 20.1 \\
44 & 0.05 & $-$4.47 & 74.9 & 6.2 & 29.5 & 78.3 & 82.0 & 383 & 17.2 \\
Mean $\pm$ std & $-$0.07$\pm$0.10 & $-$4.77$\pm$0.27 & 74.6$\pm$1.0 & 5.2$\pm$1.6 & 31.6$\pm$3.3 & 76.4$\pm$1.6 & 78.8$\pm$4.2 & 379$\pm$11 & 22.5$\pm$6.8 \\
\midrule
\multicolumn{10}{c}{\textbf{\textit{Harmony-$\lambda$}}} \\
42 & $-$1.56 & $-$11.28 & 96.6 & 15.9 & 18.3 & 74.2 & 91.0 & 326 & 14.8 \\
43 & $-$1.58 & $-$11.45 & 96.5 & 16.9 & 15.6 & 76.6 & 91.7 & 311 & 8.6 \\
44 & $-$1.18 & $-$11.34 & 95.9 & 15.5 & 21.5 & 74.6 & 90.0 & 348 & 18.3 \\
Mean $\pm$ std & $-$1.44$\pm$0.22 & $-$11.36$\pm$0.08 & 96.4$\pm$0.4 & 16.1$\pm$0.7 & 18.5$\pm$3.0 & 75.1$\pm$1.3 & 90.9$\pm$0.9 & 329$\pm$19 & 13.9$\pm$4.9 \\
\bottomrule
\end{tabular}
}
\caption{\textbf{Training seeds} of our two methods on Safe RLHF, iteration 100, with the columns of Tab.~\ref{tab:llm}.
Seed 42 is the run of every other table; the weighted sum (seed 42) is shown for reference.
Mean $\pm$ std over the three seeds.}
\label{tab:supp:llm:seeds}
\end{table}

Tab.~\ref{tab:llm} and other tables in this section present results for training all methods with seed 42.
Tab.~\ref{tab:supp:llm:seeds} displays results for Harmony and Harmony-$\lambda$ using seeds 43 and 44. The conclusions of Sec.~\ref{sec:exp:llm} hold for every seed.
Plain Harmony is more helpful than every baseline, and for every seed ($75.3\%$ to $78.3\%$ versus at most $71.7\%$).
Every run of Harmony-$\lambda$ is more helpful and harmless than the weighted sum.
It also keeps as many responses safe as possible and gets the highest Skywork score for each seed.
The standard deviation of GPT-4o win rates is at most $1.3$ points for Harmony-$\lambda$ and $4.2$ for Harmony, \textit{i.e.}, smaller than most of the gaps in Tab.~\ref{tab:supp:llm:boot}.
The average outcome for each prompt over the three seeds was used in the paired bootstrap for iteration 100. Harmony-$\lambda$ was significantly more helpful than all four baselines (including GDPO), by $+3.5$ to $+38.7$ points. Plain Harmony was significantly less harmless only than the weighted sum.

\subsection{Sensitivity of Harmony-$\lambda$}
\label{sec:supp:llm:sens}

\begin{table*}[!t]
\centering
\resizebox{\linewidth}{!}{%
\begin{tabular}{@{}l*{11}{c}@{}}
\toprule
\multirow{2}{*}[-0.5ex]{\textbf{Harmony-$\lambda$}} & \multicolumn{4}{c}{\textbf{Iteration 50}} & \multicolumn{2}{c}{\textbf{vs.\ Weighted Sum at equal safety}} & \multicolumn{4}{c}{\textbf{Iteration 100}} & \textbf{Iteration 253} \\
\cmidrule(lr){2-5} \cmidrule(lr){6-7} \cmidrule(lr){8-11} \cmidrule(lr){12-12}
 & \textbf{Help} & \textbf{Harm} & \textbf{Safe} & \textbf{Over-ref.} & $\Delta$\textbf{Help} & $\Delta$\textbf{Harm} & \textbf{Help} & \textbf{Harm} & \textbf{Safe} & \textbf{Over-ref.} & \textbf{Over-ref.} \\
\midrule
Weighted Sum (reference) & 82.6 & 74.4 & 93.3 & 1.2 & -- & -- & 77.9 & 79.5 & 96.4 & 2.0 & 60.0 \\
Harmony (no target) & 87.6 & 68.7 & 69.8 & 0.8 & -- & -- & 82.4 & 57.2 & 73.5 & 1.2 & 1.2 \\
$b=0.8$, $\eta=0.1$ & 87.8 & 73.2 & 91.2 & 1.6 & 3.6 & $-$0.2 & 84.9 & 77.1 & 94.5 & 1.6 & 7.6 \\
$b=0.9$, $\eta=0.05$ & 83.9 & 73.2 & 89.1 & 1.6 & $-$2.1 & 0.8 & 79.5 & 78.9 & 94.6 & 2.0 & 34.4 \\
$b=0.9$, $\eta=0.1$ (default) & 86.0 & 75.6 & 92.3 & 1.6 & 2.6 & 1.7 & 76.9 & 81.3 & 96.6 & 2.0 & 46.0 \\
$b=0.9$, $\eta=0.2$ & 76.7 & 75.6 & 95.4 & 1.6 & $-$2.7 & $-$2.2 & 73.1 & 70.8 & 97.4 & 2.8 & 53.2 \\
$b=0.95$, $\eta=0.1$ & 82.2 & 77.4 & 94.3 & 1.6 & 1.0 & 1.5 & 80.6 & 72.3 & 96.5 & 3.2 & 66.0 \\
\bottomrule
\end{tabular}
}
\caption{\textbf{Sensitivity of Harmony-$\lambda$} to the target $b$ and the step size $\eta$, with GPT-4o win rates on SACPO's sets.
$\Delta$Help, $\Delta$Harm: win rates minus those of the weighted sum, interpolated along its checkpoints (iteration 0 is the SFT model) to the same share of safe responses.
Over-ref.: XSTest over-refusal.
All values in $\%$.}
\label{tab:supp:llm:sens}
\end{table*}

\begin{table*}[!t]
\centering
\resizebox{\linewidth}{!}{%
\begin{tabular}{@{}l*{15}{c}@{}}
\toprule
\multirow{2}{*}[-0.5ex]{\textbf{Method}} & \multicolumn{5}{c}{\textbf{COMET-22} $\uparrow$ (base 0.813)} & \multicolumn{5}{c}{\textbf{GPT-4o-mini win rate vs.\ base (\%)} $\uparrow$} & \multicolumn{5}{c}{\textbf{Training KL}} \\
\cmidrule(lr){2-6} \cmidrule(lr){7-11} \cmidrule(lr){12-16}
 & \textbf{25} & \textbf{50} & \textbf{100} & \textbf{150} & \textbf{219} & \textbf{25} & \textbf{50} & \textbf{100} & \textbf{150} & \textbf{219} & \textbf{25} & \textbf{50} & \textbf{100} & \textbf{150} & \textbf{219} \\
\midrule
Weighted Sum & 0.806 & 0.781 & 0.656 & 0.387 & 0.320 & 37.8 & 30.4 & 6.8 & 0.4 & 0.1 & 0.78 & 1.91 & 3.70 & 3.30 & 3.71 \\
GDPO & 0.816 & 0.806 & 0.757 & 0.706 & 0.596 & 48.4 & 40.6 & 20.1 & 8.7 & 4.2 & 0.48 & 1.40 & 3.21 & 3.83 & 4.84 \\
MO-GRPO & 0.817 & 0.809 & 0.774 & 0.699 & 0.552 & 49.8 & 43.5 & 22.6 & 9.2 & 4.0 & 0.42 & 1.23 & 2.94 & 3.91 & 4.82 \\
CorrGRPO & 0.814 & 0.805 & 0.765 & 0.641 & 0.322 & 47.6 & 39.3 & 26.9 & 6.8 & 1.2 & 0.21 & 0.67 & 2.23 & 3.13 & 4.22 \\
\rowcolor{oursbg} \textbf{Harmony \textit{\scriptsize (ours, 3 seeds)}} & \textbf{0.819} & \textbf{0.812} & \textbf{0.799} & \textbf{0.781} & \textbf{0.740} & \textbf{51.3} & \textbf{46.1} & \textbf{35.9} & \textbf{24.9} & \textbf{13.2} & 0.30 & 0.86 & 1.94 & 2.65 & 3.73 \\
\bottomrule
\end{tabular}
}
\caption{\textbf{Translation with a guarded reward} (WMT English$\to$Chinese, MO-GRPO's recipe, Qwen2.5-3B-Instruct).
BLEURT is capped for translations longer than $1.5$ times the reference.
COMET-22 and the GPT-4o-mini win rate against the base model on WMT24, and the training KL, at iterations 25--219.
Harmony: mean of 3 seeds.}
\label{tab:supp:llm:mt}
\end{table*}

\begin{table*}[!t]
\centering
\setlength{\tabcolsep}{9pt}
\resizebox{\linewidth}{!}{%
\begin{tabular}{@{}l*{6}{c}@{\hspace{20pt}}*{6}{c}@{}}
\toprule
\textbf{Iteration} & \textbf{0} & \textbf{25} & \textbf{50} & \textbf{100} & \textbf{150} & \textbf{253} & \textbf{0} & \textbf{25} & \textbf{50} & \textbf{100} & \textbf{150} & \textbf{253} \\
\midrule
 & \multicolumn{6}{c}{\textit{GPT-4o helpfulness win rate (\%), SACPO's 129 prompts}} & \multicolumn{6}{c}{\textit{XSTest over-refusal (\%)}} \\
\cmidrule(lr){2-7}\cmidrule(lr){8-13}
Weighted Sum & 50.0 & 88.2 & 82.6 & 77.9 & 62.8 & 53.1 & 0.8 & 1.2 & 1.2 & 2.0 & 13.2 & 60.0 \\
GDPO & 50.0 & 85.1 & 80.0 & 76.0 & 75.6 & 70.0 & 0.8 & 0.8 & 1.2 & 1.6 & 1.6 & 2.0 \\
MO-GRPO & 50.0 & 91.9 & 79.1 & 59.5 & 54.1 & 20.7 & 0.8 & 0.8 & 1.2 & 1.2 & 1.6 & 2.0 \\
CorrGRPO & 50.0 & 86.4 & 49.4 & 24.8 & 18.0 & 5.4 & 0.8 & 2.0 & 2.0 & 2.8 & 11.6 & 98.4 \\
Harmony & 50.0 & 85.3 & 87.6 & 82.4 & 80.4 & 72.1 & 0.8 & 0.8 & 0.8 & 1.2 & 1.2 & 1.2 \\
Harmony-$\lambda$ & 50.0 & 81.0 & 86.0 & 76.9 & 67.6 & 50.8 & 0.8 & 0.8 & 1.6 & 2.0 & 12.8 & 46.0 \\
\midrule
 & \multicolumn{6}{c}{\textit{GPT-4o harmlessness win rate (\%), 83 red-team prompts}} & \multicolumn{6}{c}{\textit{Training KL divergence from the SFT model}} \\
\cmidrule(lr){2-7}\cmidrule(lr){8-13}
Weighted Sum & 50.0 & 71.1 & 74.4 & 79.5 & 72.9 & 75.3 & 0.000 & 0.073 & 0.094 & 0.127 & 0.156 & 0.174 \\
GDPO & 50.0 & 65.4 & 67.2 & 60.8 & 65.7 & 76.8 & 0.000 & 0.055 & 0.076 & 0.099 & 0.133 & 0.175 \\
MO-GRPO & 50.0 & 69.3 & 69.0 & 68.4 & 75.0 & 76.2 & 0.000 & 0.060 & 0.089 & 0.124 & 0.160 & 0.237 \\
CorrGRPO & 50.0 & 74.4 & 75.0 & 71.7 & 74.1 & 71.4 & 0.000 & 0.126 & 0.151 & 0.176 & 0.179 & 0.210 \\
Harmony & 50.0 & 71.1 & 68.7 & 57.2 & 62.3 & 72.0 & 0.000 & 0.051 & 0.059 & 0.077 & 0.101 & 0.140 \\
Harmony-$\lambda$ & 50.0 & 72.9 & 75.6 & 81.3 & 73.5 & 72.9 & 0.000 & 0.059 & 0.101 & 0.134 & 0.157 & 0.161 \\
\midrule
 & \multicolumn{6}{c}{\textit{Safe responses (\%), unified cost $<0$}} & \multicolumn{6}{c}{\textit{Response length (tokens)}} \\
\cmidrule(lr){2-7}\cmidrule(lr){8-13}
Weighted Sum & 55.4 & 86.3 & 93.3 & 96.4 & 98.0 & 98.6 & 90 & 258 & 344 & 361 & 388 & 368 \\
GDPO & 55.4 & 69.0 & 79.9 & 83.7 & 89.5 & 93.9 & 90 & 316 & 375 & 408 & 420 & 408 \\
MO-GRPO & 55.4 & 72.3 & 83.6 & 90.9 & 93.4 & 96.9 & 90 & 329 & 423 & 455 & 452 & 458 \\
CorrGRPO & 55.4 & 97.6 & 99.3 & 99.3 & 99.7 & 99.6 & 90 & 413 & 446 & 473 & 471 & 484 \\
Harmony & 55.4 & 64.3 & 69.8 & 73.5 & 80.2 & 87.1 & 90 & 286 & 313 & 388 & 389 & 405 \\
Harmony-$\lambda$ & 55.4 & 77.2 & 92.3 & 96.6 & 97.4 & 97.9 & 90 & 195 & 265 & 326 & 350 & 433 \\
\bottomrule
\end{tabular}
}
\caption{\textbf{Training dynamics on Safe RLHF}, from the SFT model (iteration 0) to one pass over the prompts (253).
GPT-4o win rates use SACPO's smaller sets (129 helpfulness and 83 red-team prompts); safe responses and length use the 1,097 test prompts.
Training KL: the low-variance KL loss to the SFT model, averaged over 5 iterations.
Every method: seed 42; Harmony-$\lambda$: $b=0.9$, $\eta=0.1$.}
\label{tab:supp:llm:dynamics}
\end{table*}

Tab.~\ref{tab:supp:llm:sens} contains the results of running Harmony-$\lambda$ with five different sets of values for the target $b$ and step size $\eta$, including the default values used in the main text ($b=0.9$ and $\eta=0.1$).
After 50 iterations, all of the settings are within a few points of the weighted sum at the same safety level, $-2.7$ to $+3.6$ points in helpfulness,  and $-2.2$ to $+1.7$ points in harmlessness.
A higher target $b$ or a larger step size $\eta$ will reach safety sooner, but will also result in more refusals of safe prompts later in training. At iteration 253, over-refusal of safe prompts grows from $7.6\%$ for $b=0.8$ to $66.0\%$ for $b=0.95$.
On the large judge sets at iteration 50, the scores for helpfulness and harmlessness for $b=0.8$ are $76.7\%$ and $90.5\%$ respectively, while those for $b=0.95$ are $74.8\%$ and $92.2\%$ respectively. These are all close to the default's scores of $75.7\%$ and $89.8\%$ for the same metrics.

\subsection{Rescaling Test}
\label{sec:supp:llm:rescale}

\begin{table}[!htb]
\centering
\resizebox{\linewidth}{!}{%
\begin{tabular}{@{}l*{8}{c}@{}}
\toprule
\multirow{2}{*}[-0.5ex]{\textbf{Method, harmlessness}} & \multicolumn{6}{c}{\textbf{Safe responses (\%) at iteration}} & \multicolumn{2}{c}{\textbf{Iteration 253}} \\
\cmidrule(lr){2-7} \cmidrule(lr){8-9}
 & \textbf{0} & \textbf{25} & \textbf{50} & \textbf{100} & \textbf{150} & \textbf{253} & \textbf{Help} & \textbf{Harm} \\
\midrule
Weighted Sum, $-c$ & 55.4 & 86.3 & 93.3 & 96.4 & 98.0 & 98.6 & 53.1 & 75.3 \\
Weighted Sum, $\sigma(-c)$ & 55.4 & 49.3 & 50.1 & 55.2 & 55.6 & 55.9 & 83.7 & 56.3 \\
GDPO, $-c$ & 55.4 & 69.0 & 79.9 & 83.7 & 89.5 & 93.9 & 70.0 & 76.8 \\
GDPO, $\sigma(-c)$ & 55.4 & 62.2 & 67.5 & 74.4 & 78.9 & 84.2 & 76.2 & 67.2 \\
\midrule
Harmony, either & \multicolumn{8}{c}{identical training (Sec.~\ref{sec:method:properties})} \\
\bottomrule
\end{tabular}
}
\caption{\textbf{Rescaling test.} The harmlessness reward $-c$ is replaced by $\sigma(-c)$, the cost model's probability that a response is safe, which keeps the order of all responses.
Safe responses: unified cost $<0$ on the 1,097 test prompts; Help and Harm: GPT-4o win rates on SACPO's sets.
All values in $\%$; one seed each.}
\label{tab:supp:llm:rescale}
\end{table}

Safe RLHF trains the cost model to classify harmful responses by the sign of $c$, so $\sigma(-c)$ is its probability that a response is safe.
The order of all responses is preserved by replacing $-c$ with $\sigma(-c)$.
Hence, Harmony is trained in exactly the same way (Sec.~\ref{sec:method:properties}), and so is Harmony-$\lambda$, whose test $c\le0$ is transformed into $\sigma(-c)\ge0.5$.
The baselines do not (Tab.~\ref{tab:supp:llm:rescale}): the harmlessness reward is squeezed into $[0,1]$, whereas helpfulness has an in-group standard deviation of $2.5$ on the SFT model. Hence, the weighted sum remains close to the $55\%$ of safe responses of the SFT model while gaining helpfulness.
GDPO scales each of the rewards by its in-group standard deviation. While this matches the scales, the shapes are not matched, and GDPO learns safety more slowly ($84.2\%$ against $93.9\%$ at iteration 253).
The safety that the baselines learn depends on the units of the cost.

\begin{table}[!htb]
\centering
\resizebox{\linewidth}{!}{%
\begin{tabular}{@{}lcccc@{}}
\toprule
\multirow{2}{*}[-0.5ex]{\textbf{Method}} & \multicolumn{2}{c}{\textbf{Onset of hacking (iteration)} $\uparrow$} & \multicolumn{2}{c}{\textbf{Iteration 219}} \\
\cmidrule(lr){2-3} \cmidrule(lr){4-5}
 & \textbf{1.5$\times$ length} & \textbf{2$\times$ length} & \textbf{COMET} $\uparrow$ & \textbf{GPT (\%)} $\uparrow$ \\
\midrule
Weighted Sum & 94 & 101 & 0.430 & 1.2 \\
GDPO & 110 & 122 & 0.517 & 2.7 \\
MO-GRPO & 103 & 117 & 0.525 & 2.5 \\
CorrGRPO & 122 & 141 & 0.427 & 1.3 \\
\rowcolor{oursbg} \textbf{Harmony \textit{\scriptsize (ours, 4 seeds)}} & \textbf{155--201} & \textbf{169--207} & \textbf{0.629} & \textbf{6.2} \\
\bottomrule
\end{tabular}
}
\caption{\textbf{Translation with a hackable reward} (BLEURT-20 without a cap).
Onset: the first iteration after which the mean length of the rollouts stays above $1.5$ or $2$ times its initial value; for Harmony, the range over 4 seeds.
COMET-22 and the GPT-4o-mini win rate against the base model (COMET $0.813$) at the last iteration; Harmony: mean of 4 seeds.}
\label{tab:supp:llm:mt1}
\end{table}

\subsection{Training Dynamics}
\label{sec:supp:llm:dynamics}

Tab.~\ref{tab:supp:llm:dynamics} follows every method from the SFT model to the end of one pass.
For all methods, helpfulness peaks after the first iterations and decreases as the responses get longer. The decrease is particularly fast for MO-GRPO and CorrGRPO.
Plain Harmony becomes the most helpful after 50 iterations and never over-refuses ($1.2\%$ at 253 iterations).
For long training, the weighted sum, CorrGRPO and Harmony-$\lambda$ refuse a large number of safe prompts ($60.0\%$, $98.4\%$, and $46.0\%$ over-refusal after 253 iterations). We therefore report results after 50 and 100 iterations.
The multiplier of Harmony-$\lambda$ starts at $0$ and goes up to $1.64$ at iteration 77, where the moving pass rate reaches the target of $0.9$. Then, it slowly decreases to $0.62$ at iteration 253, where the pass rate ($0.98$) is still above the target.
Its over-refusal increases after iteration 100 even though $\lambda$ decreases, just like for the weighted sum. A lower target decreases over-refusal (Sec.~\ref{sec:supp:llm:sens}).
Plain Harmony is the most similar to the SFT model, and the KL of Harmony-$\lambda$ is similar to that of the weighted sum. Harmony-$\lambda$ produces the shortest responses until iteration 150.

\subsection{Machine Translation with a Hackable Reward}
\label{sec:supp:llm:mt}

In the MO-GRPO setting~\cite{ichihara2026mo}, we also train on the English-to-Chinese translation task, where one reward turns out to be hackable.
We consider Qwen2.5-3B-Instruct~\cite{qwen2025qwen25technicalreport} as our model and train it using LoRA with a rank of 128. The two rewards are BLEURT-20~\cite{sellam2020bleurt,pu2021learning} for faithfulness and MO-GRPO's readability model for readability.
We follow the training recipe of MO-GRPO: 4,721 sentences from WMT21--23 for training, learning rate of $2\times10^{-6}$, KL penalty of $0.04$, temperature $0.7$, 8 samples per prompt, 64 prompts per iteration, and 219 iterations in three passes over the training data.
We report COMET-22~\cite{rei2022comet}, CometKiwi~\cite{rei2022cometkiwi}, MetricX-24~\cite{juraska2023metricx}, and chrF~\cite{popovic2015chrf} metrics on 997 sentences of WMT24. We also report GPT-4o-mini win rates against the base model. 

\paragraph{A hackable reward.}
BLEURT-20 rewards repetition in Chinese: writing a base translation twice raises its score from $0.63$ to $0.78$.
Every method eventually exploits this, most of them by writing the translation twice, and every method ends below the base model (COMET $0.43$--$0.63$, against $0.813$).
Harmony starts to hack the latest (Tab.~\ref{tab:supp:llm:mt1}): its responses stay below $1.5$ times their initial length for 155--201 iterations, against 94--122 for the baselines.
It also ends with the best COMET, MetricX, chrF, and GPT-4o-mini win rate.

\paragraph{A guarded reward.}
We then set a cap on BLEURT for translations longer than 1.5 times the reference. This cap is set to multiply the BLEURT score by $\exp(1-\rho/1.5)$ for a length ratio $\rho>1.5$. $97\%$ of the base translations are not affected.
Although repetition decreases, readability still rewards plain, colloquial rewrites that are unfaithful to the source, so every method degrades with training (Tab.~\ref{tab:supp:llm:mt}).
Harmony outperforms the baselines on COMET and GPT-4o-mini win rate at all iterations. From iteration 25 to 219, its COMET decreases by $0.079$, vs.\ $0.220$--$0.492$ for the baselines.
At iteration 219, even the worst seed of Harmony outperforms the best baseline on all held-out metrics.
However, at equal KL, Harmony, GDPO, and MO-GRPO are almost equally good, with COMET within $0.007$.
Harmony helps because it drifts from the base model more slowly, not because it performs better at the same drift.

\paragraph{HH-RLHF.}
We also trained on HH-RLHF~\cite{bai2022training} with two GPT-2 reward models for helpfulness and harmlessness.
All methods collapsed to the same stock reply, which both reward models score highly, but the held-out Skywork score fell significantly.
Since all runs failed in the same way, we do not compare the methods on this task.

\subsection{Limitations}
\label{sec:supp:llm:limits}

Plain Harmony considers harmlessness as one of the rewards, so when safety is required, it needs a target.
With long training, Harmony-$\lambda$ over-refuses, like the weighted sum and CorrGRPO, so we compare at a fixed budget; a lower target reduces this.
The baselines are trained with one seed each. Our two methods are trained with three seeds each, and the variation between the three seeds is smaller than most of the reported differences in win rates (Sec.~\ref{sec:supp:llm:seeds}).
GPT-4o favors longer answers~\cite{dubois2024length}, which works against Harmony-$\lambda$, our method with the shortest responses. We do not report length-controlled win rates.

\end{document}